\documentclass[conference]{IEEEtran}
\IEEEoverridecommandlockouts

\usepackage{cite}
\usepackage{amsmath,amssymb,amsfonts}
\usepackage{algorithmic}
\usepackage{graphicx}
\usepackage{subcaption}
\usepackage{textcomp}
\usepackage{xcolor}
\usepackage{mathstuff}
\usepackage{tikz}
\usepackage{multirow}
\usepackage{booktabs}
\usetikzlibrary{shapes,positioning,decorations.pathmorphing,fit,shapes,calc, chains}
\usepackage{pifont}
\usepackage{url}
\usepackage{hyperref}
\usepackage[resetlabels]{multibib}
\newcites{app}{Appendix References}
\makeatletter
\newcommand*{\app@prefixkeys}[1]{%
  \def\app@keys{}%
  \@for\app@key:=#1\do{%
    \edef\app@keys{\ifx\app@keys\@empty\else\app@keys,\fi app:\app@key}}}
\renewcommand*{\citeapp}[2][]{%
  \if@filesw\immediate\write\@auxoutapp{\string\citation{#2}}\fi
  \app@prefixkeys{#2}%
  \begingroup\@fileswfalse
  \ifx\relax#1\relax\expandafter\cite\expandafter{\app@keys}%
  \else\expandafter\app@citeopt\expandafter{\app@keys}{#1}\fi
  \endgroup}
\newcommand*{\app@citeopt}[2]{\cite[#2]{#1}}
\let\app@bibliography\bibliographyapp
\renewcommand*{\bibliographyapp}[1]{{%
  \let\app@bibitem\bibitem
  \renewcommand*{\bibitem}[2][]{%
    \ifx\relax##1\relax\app@bibitem{app:##2}\else\app@bibitem[##1]{app:##2}\fi}%
  \app@bibliography{#1}}}
\makeatother
\usepackage{algorithm2e}
\usepackage{cases}

\usepackage{chngcntr}
\usepackage{etoolbox}
\usepackage{float}
\usepackage{eso-pic}
\AddToShipoutPictureBG*{\AtPageUpperLeft{\put(\LenToUnit{0.62in},\LenToUnit{-0.55in}){\includegraphics[width=1.5in]{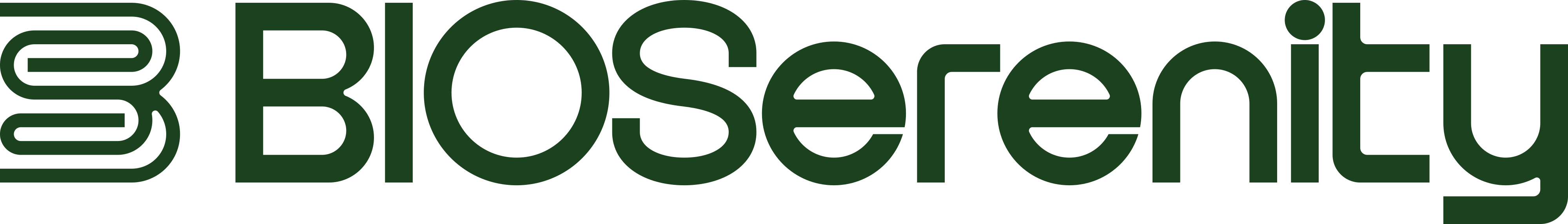}}}}
\AtBeginEnvironment{table}{\small}
\AtBeginEnvironment{table*}{\small}
\begin{document}
\bstctlcite{IEEEexample:BSTcontrol}
\bstctlcite[@auxoutapp]{IEEEexample:BSTcontrol}

\title{BioSerenity-$\mathcal{H}$1: Pretraining EEG Foundation Models with Entropy-Based Deep Clustering\thanks{Correspondence: antoine.honore@bioserenity.com}}
\author{\IEEEauthorblockN{Antoine Honoré$^\star$, Mohamed Rahmouni$^\star$, Samuel Graepler$^{\star\dagger}$, Ruggero G. Bettinardi$^\star$, Ulysse Gimenez$^\star$}
\IEEEauthorblockA{$^\star$\textit{Data Science Team, BioSerenity, Paris, France}\\$^\dagger$\textit{Faculty of Mathematics and Computer Science, Universität Leipzig, Germany}
}}

\maketitle

\begin{abstract}
Foundation models pretrained without labels on large EEG corpora promise representations that transfer to clinical tasks, where labeled recordings are scarce.
Most of them are pretrained by masked reconstruction, which gives no explicit control over the structure of their embedding space.
We introduce BioSerenity-$\mathcal{H}$1, a family of EEG foundation models that adds an entropy-based clustering regularizer of the embeddings to masked reconstruction.
The clustering loss treats each embedding as cluster assignment logits.
It lowers the entropy of each assignment and raises the entropy of their batch mean.
We pretrain four model sizes, from $7.1$M to $109.2$M parameters, on up to $36$k hours of clinical and sleep EEG.
The clustering loss is compared with an effective-rank regularizer and with reconstruction alone.
Both regularizers raise the effective rank for a few percent of the compute cost.
The clustering loss reorganizes the embedding space into many small, tight groups.
It keeps more of the spectral content of the patches than the effective-rank regularizer.
Probing on $13$ downstream tasks shows that a regularized backbone is the best at every size.
The gain of the clustering loss over reconstruction alone grows with model size, up to $+0.024$ AUPRC for our largest model.
On $20$ tasks of the NeuralBench benchmark, with its leaderboard protocol, our largest model has the best average rank of $19$ models ($4.8$, against $5.5$ for LaBraM).
On the $7$ clinical tasks, it is second to BioSerenity-E1.
It ranks first on sleep staging.
\end{abstract}

\begin{IEEEkeywords}
    Electroencephalography, foundation models, self-supervised learning, masked autoencoders, deep clustering, entropy regularization, dimensional collapse, effective rank.
\end{IEEEkeywords}

\section{Introduction}\label{sec:introduction}

Electroencephalography (EEG) is a widely used routine clinical examination in various medical contexts.
Hospitals use it to assess epilepsy and coma while sleep laboratories record it overnight in polysomnography.
Thus, unlabeled recordings accumulate rather rapidly and several institutions released large EEG databases~\cite{obeidTempleUniversityHospital2016,shiraziHBNEEGFAIRImplementation2024}.
However, records often differ in montage, channel count, duration and population, making the construction of consistent annotated clinical datasets tedious and costly.
This motivated the development of EEG foundation models: encoders pretrained by self-supervision on large unlabeled corpora, then adapted to downstream tasks~\cite{mushtaqOneHundredYears2024}.

The first such models pretrain transformers with contrastive or masked waveform reconstruction objectives~\cite{kostasBENDRUsingTransformers2021,wangCBraModCrissCrossBrain2025}.
Spectral reconstruction objectives suit EEG, whose clinical reading relies on rhythms and band powers.
Certain models predict the discrete codes of a vector-quantized tokenizer~\cite{bettinardiBioSerenityE1SelfsupervisedEEG2025,jiangLargeBrainModel2024}, or reconstruct the signal in both the time and the frequency domains~\cite{yuanBrainWaveBrainSignal2024,xiongALFEEAdaptiveLarge2025}.
Masked spectrogram reconstruction was introduced for intracranial recordings~\cite{wangBrainBERTSelfsupervisedRepresentation2023}.
BioSerenity-E1 reconstructs the log-spectrum of scalp EEG patches~\cite{bettinardiBioSerenityE1SelfsupervisedEEG2025}.
Variable montages are handled either by learned queries that map any set of channels to a fixed latent~\cite{donerLUNAEfficientTopologyagnostic2025}, or by positional encodings of the 3D electrode coordinates and of time~\cite{ouahidiREVEFoundationModel2025,warnerZUNAFlexibleEEG2026}.
Models pretrained on large hospital and sleep laboratory corpora report broad clinical transfer~\cite{sunUnifiedComprehensiveAutomated2026,thapaMultimodalSleepFoundation2026}.
Although, the benefit of EEG foundation models over task-specific training remains debated.

Independent benchmarks report that tuned supervised baselines match or outperform foundation models with far fewer parameters~\cite{wangEEGFMAuditSystematicEvaluation2026,leeAreLargeBrainwave2025}, in particular under the distribution shifts of clinical data~\cite{kastratiEEGBenchBenchmarkEEG2025}.
Frozen linear probing falls behind full fine-tuning~\cite{liuEEGFMCompassProgressBenchmarking2026}.
This indicates that pretrained embeddings with predictive features are typically not linearly separable for most tasks.
Similarly, evidence on scaling is mixed.
For one benchmark, larger models and more diverse pretraining data do rank better \cite{luOmniEEGBenchStandardizedEvaluation2026}.
Other studies find that data volume and training length matter more than parameter count~\cite{hanDIVER1ScalingIntracranial2025,liuEEGFMCompassProgressBenchmarking2026}.
Scale alone does not explain transfer either~\cite{xiongEEGFMBenchComprehensiveBenchmark2026}.
The pretraining objective thus remains a key factor of transfer.
This work therefore focuses on the structure that the pretraining objective gives to the embedding space.
We ask whether organizing the embeddings into clusters, beyond raising their effective rank, improves the transfer of a reconstruction-based EEG foundation model.

\begin{figure}[!t]
    \centering
    \begin{subfigure}{\linewidth}
        \centering
        \includegraphics[width=\linewidth]{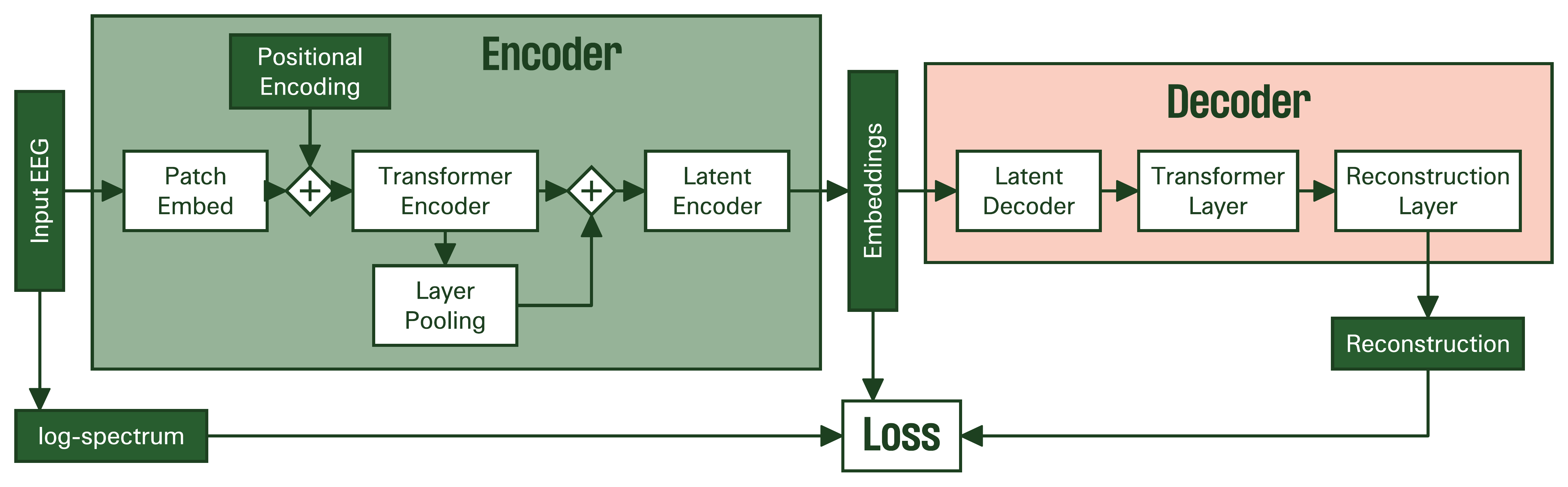}
        \caption{Model block diagram with its main stages: encoder, latent bottleneck and decoder of BioSerenity-$\mathcal{H}$1, trained to reconstruct the log-spectrum of every patch.}
        \label{fig:model_overview}
    \end{subfigure}
    \vspace{1em}
    \begin{subfigure}{\linewidth}
        \centering
        \includegraphics[width=\linewidth]{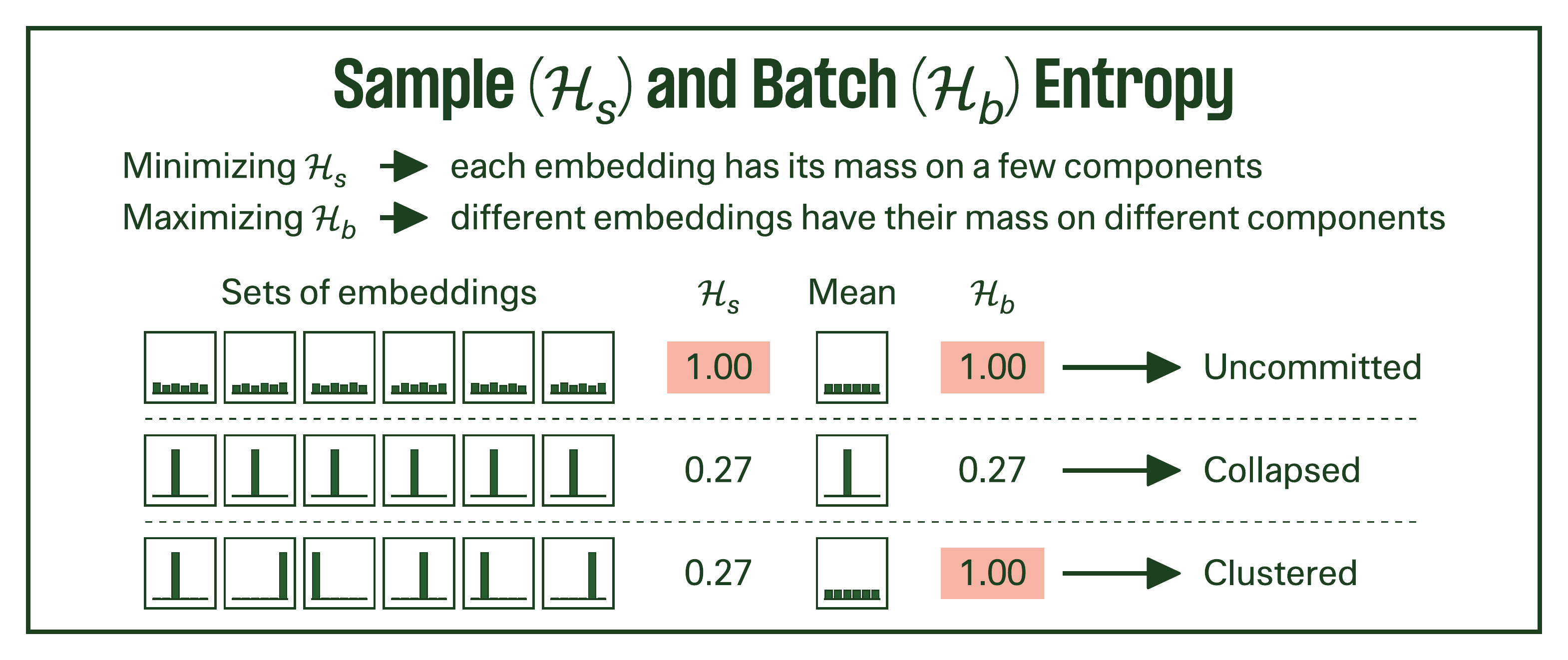}
        \caption{Sample and batch entropy (Eq.~\eqref{eq:se}) on three schematic sets of six embeddings.
        Each embedding is depicted as its softmax over the $d$ embedding components, next to the mean softmax of the set.}
        \label{fig:intuition}
    \end{subfigure}
    \caption{\textbf{BioSerenity-$\mathcal{H}$1.} Overview of the model architecture and of the latent space regularization.}
    \label{fig:model}
\end{figure}

\subsection{Contributions}\label{sec:intro-contributions}
In this work, we propose an EEG foundation model that structures the embedding space while keeping a high effective rank.
Our contributions are:
\begin{enumerate}
    \item BioSerenity-$\mathcal{H}$1, an EEG foundation model that reconstructs the log-spectrum of input patches, with a new \emph{entropy-based deep clustering loss} on the patch embeddings.
        We interpret this loss as the evidence lower bound of a variational autoencoder whose latent prior is a mixture of $d$ Dirac distributions on the canonical basis.
    \item A systematic evaluation of latent regularization: a sweep of $22$ configurations at each of four model sizes, from $7.1$M to $109.2$M parameters, pretrained on up to $36$k hours of clinical and sleep EEG.
        The configurations are reconstruction alone, batch entropy alone, and the clustering loss and an effective-rank regularizer, each swept over ten weights ($\mu_s$ and $\mu_b$).
        They are compared on reconstruction, sample entropy, effective rank and pretraining cost.
        Both regularizers raise the effective rank for less than $5$\% of the pretraining cost.
        The clustering loss costs reconstruction only past a collapse of the sample entropy, whose weight depends on the model size.
    \item Frozen probing of $19$ BioSerenity-$\mathcal{H}$1 backbones, regularized or not, at the four sizes on $13$ downstream tasks, $8$ public and $5$ built from proprietary clinical recordings, with a multi-query attention head and $5$ probing seeds.
        A regularized backbone is the best at every size.
        At $\mu_s = 0.1$, the gain of the clustering loss over reconstruction alone grows with model size, up to $+0.024$ AUPRC at $109.2$M.
    \item A comparison of the best backbone with BioSerenity-E1 and $17$ public models, among them $6$ EEG foundation models, on $20$ tasks of the NeuralBench benchmark, with its leaderboard protocol of end-to-end fine-tuning.
        BioSerenity-$\mathcal{H}$1 has the best average rank over all $20$ tasks ($4.8$, against $5.5$ for LaBraM).
        On the $7$ clinical tasks, its average rank of $4.4$ is second to BioSerenity-E1 ($2.6$).
    \item An analysis of the embedding space of the largest model with a t-SNE visualization, as well as a study of neighborhood coherence in terms of frequency content and recording conditions.
        The clustering loss reorganizes the embedding space into many small, tight groups.
        It keeps more of the spectral content of the patches than the effective-rank regularizer.
\end{enumerate}

\subsection{Related works}
We review how pretraining objectives shape the embedding space: embedding collapse, effective-rank regularization and entropy-based deep clustering.

\subsubsection{Embedding Collapse}\label{sec:intro-collapse}
Collapse in embeddings occur when embeddings are nearly constant across input patches. 
Reconstruction objectives usually prevent complete collapse, since a constant embedding cannot reconstruct diverse inputs of large cohorts.
They nonetheless do not prevent dimensional collapse, in which the embeddings have low effective rank, i.e. span a low-dimensional subspace of the embedding space~\cite{huaFeatureDecorrelationSelfsupervised2021,jingUnderstandingDimensionalCollapse2022}.
Masked autoencoders show such a collapse~\cite{zhangHowMaskMatters2022}.
An explicit uniformity term on their features raises their effective rank and improves linear probing~\cite{zhangHowMaskMatters2022}.
However, loss of feature diversity has been reported in masked modeling of time series~\cite{hanContentawareBalancedSpectrum2025,qiuEnhancingMaskedTimeseries2024}.
The decoder and its capacity relative to the encoder also play a role in embedding collapse.
A decoder that is powerful enough can reconstruct its input with little information from the embeddings.
This was seen in the posterior collapse of variational autoencoders~\cite{bowmanGeneratingSentencesContinuous2016,chenVariationalLossyAutoencoder2017}.
Conversely, when the decoder is too shallow, the last encoder blocks specialize in reconstruction rather than in representation~\cite{heMaskedAutoencodersAre2022,alkinMIMRefinerContrastiveLearning2025}.
To our knowledge, the effective rank of the embeddings of reconstruction-based EEG foundation models, and its relation to downstream performance, has not been studied.

\subsubsection{Effective-Rank Regularization}\label{sec:intro-rank}
Joint-embedding methods prevent collapse with explicit regularizers on a batch of embeddings: variance and covariance penalties~\cite{bardesVICRegVarianceInvarianceCovariance2022,zbontarBarlowTwinsSelfsupervised2021}, whitening~\cite{ermolovWhiteningSelfsupervisedRepresentation2021}, uniformity on the hypersphere~\cite{wangUnderstandingContrastiveRepresentation2020}, or coding rate and log-determinant objectives~\cite{yuLearningDiverseDiscriminative2020,ozsoySelfsupervisedLearningInformation2022}.
Several of them maximize an entropy of the eigenvalues of the embedding covariance~\cite{kimVNEEffectiveMethod2023,zhangMatrixInformationTheory2024}, whose exponential is the effective rank~\cite{royEffectiveRankMeasure2007}.
The effective rank of the embeddings correlates with downstream performance across many self-supervised models~\cite{garridoRankMeAssessingDownstream2023}.
However, it is not a sufficient predictor for downstream performances.
Other spectral measures can correlate better~\cite{agrawalAlphaReQAssessingRepresentation2022,thilakLiDARSensingLinear2024}.
Moreover, the effective rank does not describe how the embeddings are organized.
A high rank is compatible with a diffuse cloud as well as with well-separated groups.

\subsubsection{Entropy-Based Deep Clustering}\label{sec:intro-clustering}
Deep clustering targets embedding organization directly~\cite{caronDeepClusteringUnsupervised2018a}.
Information-maximizing clustering trains a network to assign each input confidently to one cluster, with a low entropy of each assignment.
It also requires all clusters to be used, with a high entropy of the mean assignment~\cite{NIPS2010_42998cf3,huLearningDiscreteRepresentations2017}.
Self-distillation methods enforce the same two properties by sharpening and centering, or by mean-entropy maximization~\cite{caronEmergingPropertiesSelfsupervised2021,assranMaskedSiameseNetworks2022}.
Clustered teacher embeddings can also serve as masked modeling targets~\cite{darcetClusterPredictLatent2025}.
Discrete tokenizers face the same problem as unused codes.
They counter it with an entropy penalty on code usage of the same two-term form~\cite{yuLanguageModelBeats2024}, or by removing the learned codebook~\cite{mentzerFiniteScalarQuantization2024}.
In all these methods, the assignment is computed by a separate prototype head, a teacher network or a codebook~\cite{vandenoordNeuralDiscreteRepresentation2017}.
In EEG, codebooks can be learned in a separate tokenization stage~\cite{bettinardiBioSerenityE1SelfsupervisedEEG2025,jiangNeuroLMUniversalMultitask2025}.
Variational autoencoders with mixture priors gave clustering a probabilistic interpretation~\cite{jiangVariationalDeepEmbedding2017,dilokthanakulDeepUnsupervisedClustering2016,tomczakVAEVampPrior2018a}.

\section{Methods}

Our model has an encoder--decoder structure, like the masked-reconstruction EEG foundation models CBraMod~\cite{wangCBraModCrissCrossBrain2025} and REVE~\cite{ouahidiREVEFoundationModel2025} (Fig.~\ref{fig:model_overview}).
A block diagram is provided in Fig.~\ref{fig:model_details}.
The overall encoding function is denoted $\mbE = \text{ Encoder}(\mbX)$ with $\mbX$ a tensor of EEG $30$-second segments and $\mbE$ the embedding vectors of $1$-second patches of EEG.
It comprises three layers: a patch embedding, a layer-pooled transformer and a latent encoder layer.
The decoding function is denoted $\hat{\mbY} = \text{ Decoder}(\mbE)$.
It consists in the inverse composition of a latent decoder layer, a transformer layer and a reconstruction layer.
In this section, $\mathrm{LN}$ denotes layer normalization~\cite{baLayerNormalization2016}.

\subsection{Model Architecture}\label{sec:architecture}

\subsubsection{Patch Embedding}
The embedding of $30$-second segments into $1$-second patches is done as follows:
\begin{equation}
    \mbe_0 = \mathrm{LN}\left(\mbW\mbs + \mbb\right) + \mbf_\text{amp}(a) + \mbp_e\in\R^{D_{enc}},\label{eq:patch-embedding}
\end{equation}
where $\mbs = \mathrm{LN}(\mbx)\in\R^P$ is the layer-normalized patch $\mbx$ of $P = 128$ samples,
$\mbW\in\R^{D_{enc}\times P}$ and $\mbb\in\R^{D_{enc}}$ are the learnable weights and bias of a linear layer,
$\mbf_\text{amp}(a)\in\R^{D_{enc}}$ is the encoding of the scalar log-amplitude $a\in\R$ of the patch (Eq.~\eqref{eq:amplitude}),
and $\mbp_e\in\R^{D_{enc}}$ its 4D positional encoding (Appendix~\ref{sec:pos-encoding}).

Each segment is first reshaped along time into non-overlapping $1$-second patches, one sequence of patches per channel.
The layer-normalized shape and the amplitude of a patch  $\mbs$ are then encoded separately.
The linear layer embeds the shape in the encoder space of dimension $D_{enc}$.
The layer-norm that follows gives every patch embedding the same scale.
The amplitude encoding is added after the layer-norm, so that the amplitude is not normalized away.
The 4D positional encoding is then added, to give each patch the position of its electrode and its time in the segment.

\paragraph{Amplitude Encoding}\label{sec:amplitude}
The amplitude of a patch $\mbx\in\R^{P}$ is encoded with a two-layer MLP of hidden width $64$,
\begin{equation}
    \mbf_\text{amp}(a) = \mbW_2\,\mathrm{GELU}(\mbw_1 a + \mbb_1) + \mbb_2 \in \R^{D_{enc}},
\end{equation}
where
\begin{equation}\label{eq:amplitude}
    a = \frac{1}{2}\log\left(\frac{\min(\sigma, \sigma_\text{max}) + \epsilon}{\sigma_c}\right) \in\R,
\end{equation}
with $\sigma$ the standard deviation of the patch, $\sigma_c = 10$, so that $a$ is of order one, $\sigma_\text{max} = 2000$, and $\epsilon = 0.1$.
$\mbW_2$ and $\mbb_2$ are initialized at zero, so that at initialization the output embedding is dependent upon the shape of the input patch alone.
Training can thus use the amplitude only where useful.

\subsubsection{Pooled Transformer layers}
Transformers with pooled intermediate layers consist of a standard multilayer transformer where intermediate layer outputs are pooled to produce an additional representation vector \cite{heTransferLearningBrain2020}.
Pooling intermediate representations helps prevent the last encoding layer from overfitting to the reconstruction task, in turn helping generalization on downstream tasks \cite{alkinMIMRefinerContrastiveLearning2025}.
The pooled representation is constructed as a weighted sum of all intermediate outputs.
It is used as an additive term to the final transformer layer output.
This is inspired by REVE, which also pools the intermediate representations, but uses the pooled vector in a secondary reconstruction objective~\cite{ouahidiREVEFoundationModel2025}.

\subsubsection{Latent Encoder, Latent Decoder and Reconstruction Layers}
The Latent Encoder layers are used to map features from $D_{enc}$ to $d$.
The decoder maps embedding dimensions from $d$ to $D_{dec}$.
Similarly, the reconstruction layer maps features with dimension $D_{dec}$ into reconstruction vectors of dimension $q$.
They are MLPs.

\subsubsection{Decoder}
The decoder follows the general structure of the encoder with fewer parameters.
A too powerful decoder can compensate for an encoder producing poor quality embeddings, for instance collapsed ones.
In such cases, low reconstruction losses can be obtained from uninformative embeddings. 
To prevent this, the number of parameters of the decoder is kept close to $2\%$ of that of the encoder.
Additional details about the decoder and its structure are provided in Appendix~\ref{app:decoder}.

\subsection{Model Training}\label{sec:training}

\subsubsection{Loss function}
The loss function is the sum of a reconstruction loss and of the entropy-based deep clustering loss:
\begin{equation}
    \mathcal{L} = \mathcal{L}_{rec}(\hat{\mbY}, \mbX) + \mathcal{L}_{DC}(\mathbf{E})
\end{equation}
where $\hat{\mbY}$ is the output reconstruction, $\mbX$ are input EEG $30$-second segments, $\mathcal{L}_{DC}$ is detailed in Section~\ref{sec:entropy_based_clustering}, and $\mathcal{L}_{rec}(\hat{\mbY}, \mbX)$ is the MSE between the output of the decoder and the log-spectrum of the input patches (Section~\ref{sec:rec-target}).

\subsubsection{Reconstruction Target}\label{sec:rec-target}
The reconstruction loss is
\begin{equation}\label{eq:rec-loss}
    \mathcal{L}_{rec}(\hat{\mbY}, \mbX) = \frac{1}{|\mathcal{V}|}\sum_{(c,n)\in\mathcal{V}} \frac{1}{q}\Big\lVert \hat{\mby}_{c,n} - \log\big(1 + S(\mbx_{c,n})\big)\Big\rVert^2,
\end{equation}
where $\mbx_{c,n}\in\R^P$ is the $n$-th $1$-second patch of channel $c$ in $\mbX$, $\hat{\mby}_{c,n}\in\R^q$ its reconstructed log-spectrum in $\hat{\mbY}$, $S(\cdot)\in\R^q$ the magnitude spectrum of a patch, and $\mathcal{V}$ the set of valid patches of the batch: the patches of every non-padded channel, whether visible to the encoder or masked, except those with a zero spectrum.
Following BioSerenity-E1~\cite{bettinardiBioSerenityE1SelfsupervisedEEG2025}, the decoder thus reconstructs the log-spectrum of each patch, $\log(1 + \cdot)$ of its spectrum, rather than its waveform.
The spectrum $S(\mbx_{c,n})$ is a multitaper estimate of the magnitude spectrum of the patch.
It averages the magnitude of the discrete Fourier transform of the patch over $5$ Slepian tapers with a time-half-bandwidth product of $3$.
At $128$\,Hz, it has $q = 65$ bins from $0$ to $64$\,Hz.

\subsubsection{Entropy-based Deep Clustering Loss}\label{sec:entropy_based_clustering}
We denote $\mbe\in\R^d$ a patch embedding vector produced by the encoder, $\tilde{\mbe}=\text{softmax}(\mbe)\in\mathcal{S}^{d-1}$ the softmax-normalized version of that vector, and $\mathbf{E}=[\mbe_1,\dots,\mbe_B]^T\in\R^{B\times d}$ a batch of $B$ embedding vectors.
We then define
\begin{equation}\label{eq:entropy}
    \mathcal{H}(\mathbf{p}) = -\frac{1}{\log d}\sum_{j=1}^d p_j\log(p_j),
\end{equation}
the Shannon entropy of a probability vector $\mathbf{p}\in\mathcal{S}^{d-1}$, normalized by its maximum $\log d$ so that $\mathcal{H}(\mathbf{p})\in[0,1]$ for any embedding size $d$.
We call $\mathcal{H}(\tilde{\mbe}_i)$ the entropy of the embedding $\mbe_i$.

For a matrix $\mathbf{E}\in\R^{B\times d}$, the sample-level entropy $\mathcal{H}_s$ and the batch-level entropy $\mathcal{H}_b$ are defined as follows:
\begin{equation}\label{eq:se}
    \mathcal{H}_s\left(\mathbf{E}\right) = \frac{1}{B} \sum_{i=1}^B \mathcal{H}\left(\tilde{\mbe}_i\right)\quad\text{ and }\quad\mathcal{H}_b\left(\mathbf{E}\right) = \mathcal{H}\left(\frac{1}{B} \sum_{i=1}^B \tilde{\mbe}_i\right).
\end{equation}
The regularization term is then defined using two hyperparameters $\mu_s,\mu_b>0$ as follows:
\begin{equation}\label{eq:dc-loss}
    \mathcal{L}_{DC}(\mathbf{E}) = \mu_s\mathcal{H}_s\left(\mathbf{E}\right) - \mu_b\mathcal{H}_b\left(\mathbf{E}\right).
\end{equation}
Fig.~\ref{fig:intuition} shows both terms on three schematic sets of embeddings.

\begin{figure}[!ht]
    \centering
    \includegraphics[width=0.4\columnwidth]{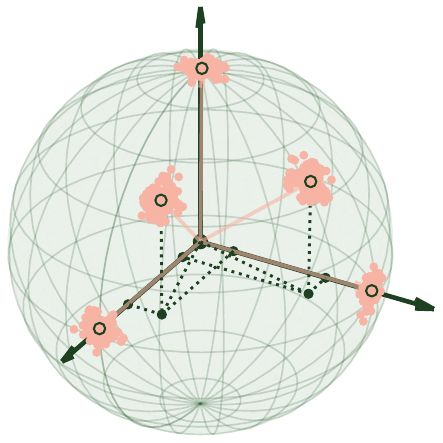}
    \caption{Schematic of the targeted patch embeddings space for $d=3$.
    Clusters lie on or between the basis vectors (green).}
    \label{fig:latent-sphere}
\end{figure}

\paragraph{Interpretation as Deep Clustering}
Deep clustering is an approach that assigns a cluster index to an input with deep-learning-based transforms.
Our loss treats a patch embedding $\mbe$ as the logits of a distribution over $d$ clusters.
Each component of its softmax is then the probability that the patch belongs to a cluster, $\tilde{e}_j = \mathbb{P}(\text{patch} \in \text{cluster } j)$.
Fig.~\ref{fig:latent-sphere} depicts such embeddings for $d=3$.
Moreover, minimizing the sample entropy minimizes an upper bound on the KL divergence from the nearest of $d$ Dirac components located on the canonical basis in $\R^d$ to each embedding (Eq.~\eqref{eq:entropy-dirac}, Appendix~\ref{app:entropy-proof}).
The approach can thus be regarded as a VAE whose latent prior is a mixture of $d$ Dirac distributions.
On the other hand, maximizing $\mathcal{H}_b$ is equivalent to a uniform prior distribution for the mean embedding vector, which ensures cluster diversity across a batch of embeddings and prevents collapse.
Further, a LayerNorm as the last step of the encoder keeps the norm of the embedding close to $\sqrt{d}$.
With unconstrained logits, the sample entropy could be minimized by letting the norm of the embedding explode.
The LayerNorm ensures that minimizing the sample entropy rotates the embedding toward a basis vector instead.

\subsubsection{Effective-Rank Loss}\label{sec:embedding-rank}

To separate the effect of clustering from that of the effective rank increase, models are also pretrained with an effective rank regularization only.

The effective rank regularization term is:
\begin{equation}\label{eq:rankme-cov-loss}
    \mathcal{L}_{rc}(\mathbf{E}) = -\mu_{rc}\,\mathrm{RankMeCov}(\mathbf{E}),
\end{equation}
where $\mu_{rc}>0$ is its weight in the global loss, and $\mathrm{RankMeCov}(\mathbf{E})$ is the effective rank of the covariance matrix of the embeddings $\mathbf{E}$, normalized by the embedding size $d$:
\begin{equation}\label{eq:rankme-cov}
    \begin{aligned}
        \mathrm{RankMeCov}(\mathbf{E}) &= \frac{1}{d}\exp\Big(-\sum_{k=1}^d p_k\log p_k\Big),
    \end{aligned}
\end{equation}
where $p_k = \frac{\sigma_k^2}{\sum_{l=1}^d\sigma_l^2}$ with $\sigma_k\geq0$ the singular values of the mean-centered embeddings $\mathbf{E}$, and $p_k$ is the share of the total variance along the $k$-th principal direction.
This is similar to RankMe \cite{garridoRankMeAssessingDownstream2023}, with the entropy of the variances instead of the singular values.
This makes directions of little variance count less in RankMeCov.
The normalization by $d$ keeps RankMeCov in $[1/d, 1]$, as the normalization by $\log d$ keeps the entropies in $[0, 1]$.
Its weight thus has about the same meaning as those of the entropy regularizers, at every embedding size $d$.
Two other measures of dimensional collapse, RankMe and PCA-99, are compared in Fig.~\ref{fig:size_comparison_ranks}.

\section{Experiments}\label{sec:experiments}

\subsection{Pretraining Datasets}\label{sec:pretrain-data}

\begin{figure}[!t]
    \centering
    \includegraphics{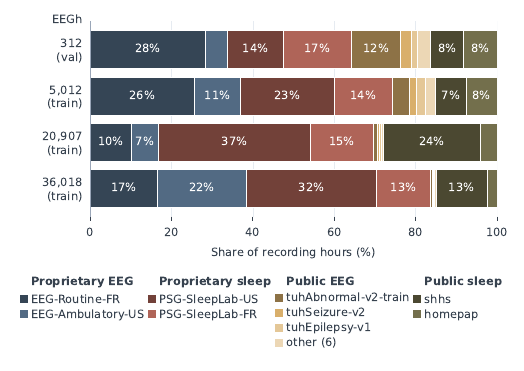}
    \caption{\textbf{Pretraining data.} Share of recording hours per source database in each pretraining dataset.
    Color is the data category and shade the database.
    Small databases are grouped as ``other''.}
    \label{fig:pretraining-datasets}
\end{figure}

\subsubsection{Preprocessing}
EEG recordings from each source database are first notch filtered at the line frequency ($60$Hz for US data, $50$Hz elsewhere), then resampled to $128$Hz and high-pass filtered with a cut-off frequency of $0.5$Hz.
Each record is then re-referenced to the common average of its channels.
The mean over the channels is subtracted from every channel at each time sample.
Records are then cut into non-overlapping $30$-second segments.

\subsubsection{Sharding}
For efficient reading during pretraining, we group up to $1024$ segments into WebDataset shards.
A shard holds segments from a single subset (train or test), a single source database and a single channel count.
Each shard is thus homogeneous in montage size.

\subsubsection{Balanced datasets}
We aim at building pretraining datasets that are balanced in terms of the type of EEG recordings the source databases contain.
Each source database we used is assigned to one of four types of EEG recordings: proprietary EEG, proprietary sleep, public EEG and public sleep.
For each dataset, we target a mix of $35$\% proprietary EEG, $30$\% proprietary sleep, $20$\% public EEG and $15$\% public sleep.
The proportions of the main contributing databases type are shown in Fig.~\ref{fig:pretraining-datasets}.
The detailed contribution of each database is given in Table~\ref{tab:pretraining-databases}.
The database subsets selection process for each pretraining dataset sizes is detailed in Appendix~\ref{app:balanced-datasets}.

\subsection{Pretraining strategy}\label{sec:pretrain-strategy}
\subsubsection{Regularization}\label{sec:regularization}
Every model size is pretrained with four families of latent regularization, added to the reconstruction loss $\mathcal{L}_{rec}$:
\begin{itemize}
    \item \textbf{basis}: no latent regularization, $\mathcal{L} = \mathcal{L}_{rec}$;
    \item \textbf{batch entropy only}: Eq.~\eqref{eq:dc-loss} with $\mu_s = 0$ and $\mu_b = 1$.
        This spreads the embeddings across the $d$ components without concentrating each embedding on few of them;
    \item \textbf{sample entropy}: the full clustering loss, Eq.~\eqref{eq:dc-loss} with $\mu_b = 1$ and $\mu_s$ swept;
    \item \textbf{RankMeCov}: $\mathcal{L} = \mathcal{L}_{rec} + \mathcal{L}_{rc}$, using Eq.~\eqref{eq:rankme-cov-loss}, with $\mu_{rc}$ swept.
\end{itemize}
The two swept weights take the same ten values, $\mu_s, \mu_{rc} \in \{10^{-4}, 3\times10^{-4}, 10^{-3}, 3\times10^{-3}, 10^{-2}, 3\times10^{-2}, 0.1, 0.3, 0.5, 1\}$.
This gives a grid of $22$ configurations per model size.
The $7.1$M and $14.2$M grids are pretrained with three seeds.
To reduce the compute cost, the $53.1$M and $109.2$M models are pretrained with one seed only.
All the other pretraining settings are shared across the grid of a size.

\subsubsection{Scaling}\label{sec:scaling}
For a complete view of the performance of our models and regularization approaches, we compare models with various sizes.
Model capacity grows through the encoder's depth and width together (Table~\ref{tab:model-sizes}).

The decoder remains a single cross-attention layer.
Its width grows with the encoder's, so that it stays at about $2$\% of the encoder parameters at every size.
The training data grows with the model, at about $10$ input patches per parameter for the $53.1$M and $109.2$M models ($11$ and $13$).
This is $21$k and $36$k hours of EEG (Table~\ref{tab:model-sizes}).
The $7.1$M and $14.2$M models share the smallest dataset, $5$k hours, at $33$ and $16$ patches per parameter.
The peak learning rate of the $109.2$M model is adjusted from that of the $53.1$M model with the power law used for REVE~\cite{ouahidiREVEFoundationModel2025} (Appendix~\ref{app:lr-scaling}).
The $7.1$M and $14.2$M models keep the learning rate of the $53.1$M model.
The optimizer, the learning-rate schedule and the compute are detailed in Appendix~\ref{app:optimizer} and~\ref{app:compute}.

\subsubsection{Electrode position noise}\label{sec:position-noise}
During pretraining, each spatial coordinate of the 4D positional encoding is perturbed with Gaussian white noise at a $30$dB signal-to-noise ratio.
Its standard deviation is $3.2$\% of the root mean square of each coordinate, about $0.018$ head radius, that is about $1.6$\,mm per axis for a $9$\,cm head radius.
One draw is made per batch and per channel, the noise is shared by all the patches of a channel.
The noise aims at improving generalization to unseen channels.
It is turned off at evaluation.

\subsubsection{Pretraining metrics}\label{sec:pretrain-metrics}
The reconstruction is measured on the validation set by its signal-to-noise ratio:
\begin{equation}\label{eq:snr}
    \mathrm{SNR} = 10\log_{10}\frac{\sum_{(c,n)} \lVert \mby_{c,n}\rVert^2}{\sum_{(c,n)} \lVert \hat{\mby}_{c,n} - \mby_{c,n}\rVert^2},
\end{equation}
where $\mby_{c,n} = \log\big(1 + S(\mbx_{c,n})\big)$ is the log-spectrum of patch $(c,n)$ (Eq.~\eqref{eq:rec-loss}), $\hat{\mby}_{c,n}$ its reconstruction, and the sums run over a group of valid patches.
Two groups are reported.
The input SNR is computed on the visible patches, which the encoder sees.
The extrapolated SNR is computed on the masked patches of the channels present in the input, which the decoder reconstructs from the visible ones (Appendix~\ref{app:model-details}).
The embeddings are described by their effective rank, RankMeCov (Eq.~\eqref{eq:rankme-cov}), and by their sample entropy $\mathcal{H}_s$ (Eq.~\eqref{eq:se}).

\subsection{Probing Tasks}\label{sec:downstream-datasets}
We evaluate our backbones with two protocols: frozen probing, to compare the regularizers and sizes, and NeuralBench, to compare BioSerenity-$\mathcal{H}$1 with public models (Table~\ref{tab:protocols}).
Our backbones are probed on $13$ downstream tasks: $12$ clinical tasks and one BCI task (motor imagery).
Eight tasks use public datasets.
Five use proprietary recordings, three from routine EEG and two from overnight polysomnography.
The proprietary recordings, used for pretraining and for these five tasks, are covered by the Ethics statement at the end of the main text.
The details are shown in Table~\ref{tab:downstream-tasks}.
Each task is described in Appendix~\ref{app:tasks}.
The pretraining data contain, without their labels, $248$ hours of TUH Abnormal v2 recordings, from both its training and evaluation sets (Table~\ref{tab:pretraining-databases}).
Some test recordings of the TUAB task may thus have been seen, unlabeled, during pretraining.

\begin{table}[t]
    \centering
    \caption{\textbf{Probing tasks.} $8$ public benchmarks and $5$ tasks built from proprietary recordings.
  Records counts the labeled records of each task (trials for BCI IV-2a).
  Record length and Channels give the range of the record durations and of the number of EEG channels over the records.}
    \label{tab:downstream-tasks}
    \setlength{\tabcolsep}{3pt}
    \begin{tabular}{lrrrr}
    \toprule
    \textbf{Task} & \textbf{Records} & \textbf{Hours} & \textbf{Record length} & \textbf{Channels} \\
    \midrule
    \multicolumn{5}{l}{\textbf{\emph{Public (8/13)}}} \\
    \textbf{TUAB} & $1\,824$ & $692.7$ & $16$\,min--$3.1$\,h & $20$--$23$ \\
    \textbf{TUEP} & $1\,144$ & $287.6$ & $5$\,s--$6.4$\,h & $19$--$23$ \\
    \textbf{HMS} & $16\,195$ & $343.1$ & $50$\,s--$57$\,min & $19$ \\
    \textbf{Helsinki seizure} & $76$ & $106.0$ & $52$\,min--$4.3$\,h & $19$ \\
    \textbf{BCI IV-2a} & $5\,165$ & $7.2$ & $5$\,s & $22$ \\
    \textbf{Dementia} & $88$ & $19.6$ & $5$\,min--$22$\,min & $19$ \\
    \textbf{PD survival} & $94$ & $4.1$ & $2$\,min--$6$\,min & $60$--$63$ \\
    \textbf{HMC sleep} & $151$ & $1\,144.2$ & $3.9$\,h--$10.9$\,h & $4$ \\
    \midrule
    \multicolumn{5}{l}{\textbf{\emph{Proprietary (5/13)}}} \\
    \textbf{Alcohol withdrawal} & $501$ & $193.1$ & $10$\,min--$21.3$\,h & $11$--$21$ \\
    \textbf{Down syndrome} & $197$ & $67.9$ & $12$\,min--$35$\,min & $8$--$21$ \\
    \textbf{Coma} & $789$ & $273.2$ & $11$\,min--$61$\,min & $9$--$21$ \\
    \textbf{Benzodiazepine use} & $1\,105$ & $9\,098.2$ & $3.2$\,h--$17.8$\,h & $4$--$8$ \\
    \textbf{Chronic kidney disease} & $1\,777$ & $14\,080.5$ & $2.0$\,h--$17.0$\,h & $4$--$8$ \\
    \bottomrule
\end{tabular}

\end{table}

\subsection{Probing Protocol}\label{sec:finetuning-strategy}
The probing evaluation uses a non-linear probing head.
The full backbone is frozen.
A head is trained against a loss based on dataset labels.
The hyperparameters of our probing approach are presented in Table~\ref{tab:ft-hparams}.
The preprocessing, splits, scoring and metrics are detailed in Appendix~\ref{app:probing-protocol}.

In total, we probe $19$ BioSerenity-$\mathcal{H}$1 backbones on the probing tasks.
For each size, basis and batch entropy only are systematically probed.
When a configuration was pretrained with several seeds, one seed was chosen arbitrarily and fixed for all sizes and regularizers, before any probing result was known.
For RankMeCov, we selected the backbones whose values of the regularizer weights leads to the maximum extrapolation SNRs: $\mu_{rc} = 0.3$ ($7.1$M, $53.1$M) or $0.1$ ($14.2$M, $109.2$M).
For sample entropy we selected the backbones with high RankMeCov ($\mu_s = 0.1$ for all sizes and $\mu_s = 0.3$ for all sizes except $109.2M$).

\subsubsection{Probing head}
The same probing head architecture is used for all probing tasks.
The head performs both the pooling of the embeddings and the final classification.
Pooling stages such as mean pooling, while generic and efficient, lead to poor performance when important patterns related to the label of interest are localized in time or space, e.g. for seizure detection tasks.
We therefore perform pooling with a multi-query attention (MQA) layer, an attention mechanism that reduces the compute time and memory footprint of the more standard multi-head attention \cite{zhaoMultiQueryMultiHeadAttention2022}.

The pooling layer is followed by a linear layer.
This combination of non-linear pooling and a linear output layer allows training a sufficiently complex head that can retrieve localized information, while evaluating the separability of the representations in their original embedding space.
The equations of the MQA head are given in Appendix~\ref{app:probing-protocol}.

\subsection{NeuralBench}\label{sec:neuralbench-setup}
We use NeuralBench to compare BioSerenity-$\mathcal{H}$1 with BioSerenity-E1 and with public models under a shared protocol~\cite{banvilleNeuralBenchUnifyingFramework2026}.
In this framework, pretrained backbones are fine-tuned end to end and averaged patch embeddings are fed to a linear head.
Each task has a single fixed split, mostly across subjects.
Models are scored over $3$ training seeds.
The NeuralBench dementia task uses the same recordings as our dementia probing task (OpenNeuro ds004504), with its own split and protocol.
We evaluate the $109.2$M backbone with sample entropy at $\mu_s = 0.1$ ($\mu_b = 1$), our best probed backbone (Section~\ref{sec:downstream}), with the NeuralBench code and protocol.
Only this backbone is evaluated on NeuralBench among ours.
We also evaluate BioSerenity-E1~\cite{bettinardiBioSerenityE1SelfsupervisedEEG2025} with the same code and protocol.
It cannot run sleep staging, whose two bipolar channels (Fpz-Cz, Pz-Oz) lie outside its $16$-channel montage.
The effect of the regularizers on the embeddings is measured by frozen probing, which evaluates the pretrained embeddings directly.
End-to-end fine-tuning changes the backbone weights, which makes it a weaker test of the quality of the pretrained embeddings.
We compare it with the $17$ models of the public leaderboard: $6$ EEG foundation models (REVE~\cite{ouahidiREVEFoundationModel2025}, LaBraM~\cite{jiangLargeBrainModel2024}, LUNA~\cite{donerLUNAEfficientTopologyagnostic2025}, CBraMod~\cite{wangCBraModCrissCrossBrain2025}, BIOT~\cite{yangBIOTCrossdataBiosignal2023} and BENDR~\cite{kostasBENDRUsingTransformers2021}), $8$ supervised architectures, a handcrafted-feature model and two trivial baselines.
We report results on $20$ tasks, in five of the eight NeuralBench categories:
\begin{itemize}
    \item \textbf{Clinical} ($7$ of $7$ tasks): clinical events, dementia, depression, Parkinson's disease, schizophrenia, seizure detection, and the detection of abnormal EEG (pathology).
    \item \textbf{BCI} ($5$ of $6$): motor execution, mental imagery, steady-state and code-modulated visual evoked potentials (SSVEP, c-VEP), and an auditory P300 speller.
    \item \textbf{Evoked responses} ($6$ of $7$): six ERP CORE components: error-related negativity (ERN), lateralized readiness potential (LRP), mismatch negativity (MMN), N170, N2pc and N400.
    \item \textbf{Sleep} ($1$ of $3$): sleep staging.
    \item \textbf{Miscellaneous} ($1$ of $2$): artifact detection.
\end{itemize}
Motor imagery, audiovisual stimuli, sleep arousal, sleep onset and reaction time are not covered.
None of the cognitive, internal state and phenotyping tasks is covered.
On each task, the $19$ models are ranked by their score.
BioSerenity-E1 is ranked on its $19$ tasks.
The ranks are then averaged over the clinical tasks, over the other tasks and over all tasks.
The tasks, splits, training settings and input preprocessing are detailed in Appendix~\ref{app:neuralbench}.

\begin{table}[t]
    \centering
    \caption{\textbf{Evaluation protocols.} Frozen probing (Section~\ref{sec:finetuning-strategy}) and NeuralBench (Section~\ref{sec:neuralbench-setup}).}
    \label{tab:protocols}
    \setlength{\tabcolsep}{3pt}
    \begin{tabular}{p{0.2\columnwidth}p{0.35\columnwidth}p{0.35\columnwidth}}
        \toprule
         & \textbf{Probing} & \textbf{NeuralBench} \\
        \midrule
        Objective & Compare regularizers and sizes & Compare with public models \\
        Backbone & Frozen & Fine-tuned end to end \\
        Head & Multi-query attention pooling and linear layer & Linear layer on the averaged patch embeddings \\
        Tasks & $13$: $8$ public, $5$ proprietary & $20$ public, in $5$ of $8$ categories \\
        Splits & Across subjects (public), across hospitals (proprietary) & One fixed split per task, mostly across subjects \\
        Metric & Test AUPRC averaged over tasks & Per-task score and average rank \\
        Seeds & $5$ probing seeds & $3$ training seeds \\
        Models & $19$ BioSerenity-$\mathcal{H}$1 backbones and BioSerenity-E1 & BioSerenity-$\mathcal{H}$1 ($109.2$M), BioSerenity-E1 and $17$ public models \\
        \bottomrule
    \end{tabular}
\end{table}

\subsection{Embedding Analysis}\label{sec:embedding-analysis}
In order to study the impact of our clustering losses, we test whether neighboring embeddings share characteristics of their input patches.
The analysis uses the test subset of the pretraining data, re-balanced to avoid biases.
We used up to $50$ full-montage records per source database, balanced over age, sex and label.
This gives $433$ records from $9$ sources in total, with three $30$-second segments per record.
Every $1$-second patch is embedded by the frozen backbone.
An untrained copy of the same backbone embeds the same patches as a reference.
Patches with a root-mean-square (RMS) amplitude outside $0.1$--$100\,\mu$V are discarded.
From the rest, $50{,}000$ patch embeddings are drawn.

Each input patch is described by its relative power in five bands ($\delta$: $1$--$4$\,Hz, $\theta$: $4$--$8$\,Hz, $\alpha$: $8$--$13$\,Hz, $\beta$: $13$--$30$\,Hz, $\gamma$: $30$--$45$\,Hz) and its RMS amplitude.
For each such quantity $f$, the neighbor correlation is
\begin{equation}\label{eq:neighbor-correlation}
    \rho_f = \mathrm{Spearman}\Big(f_i,\ \frac{1}{k}\sum_{j\in\mathcal{N}_k(i)} f_j\Big)_{i=1,\dots,n},
\end{equation}
where $f_i$ is the value of patch $i$, $\mathcal{N}_k(i)$ the $k = 10$ nearest neighbors of its embedding among the $n = 50{,}000$ embeddings (Euclidean distance), and the Spearman rank correlation is taken over the $n$ patches.
$\rho_f$ is $0$ when the neighbors are unrelated to $f$, and $1$ when they rank the patches exactly as $f$ does.
For categorical fields (channel, scalp region, data category, source database), the neighbor agreement is the mean share of the $k$ neighbors that have the patch's value.
It is compared with its chance level, the sum of the squared shares of the values.
For display, the embeddings are mapped to two dimensions by t-SNE~\cite{vandermaatenVisualizingDataUsing2008} with an exaggeration of $1$.
The sampling, the patch quantities, the neighbor readouts and the t-SNE settings are further detailed in Appendix~\ref{app:embedding-analysis}.

\section{Results}

We first describe how the latent regularizers change the following pretraining metrics across the four model sizes: reconstruction, sample entropy and effective rank (Section~\ref{sec:representation}), and compute cost (Section~\ref{sec:cost}).
We then compare the backbones by frozen probing (Section~\ref{sec:downstream}), compare the best backbone with public models on NeuralBench (Section~\ref{sec:neuralbench}), and analyze the embedding space of the largest model with and without sample entropy (Section~\ref{sec:embedding-results}).

\subsection{Reconstruction and effective rank across the regularizer sweep}
\label{sec:representation}

For each model size, we report the pretraining metrics of the regularization grid of Section~\ref{sec:regularization} at the epoch of lowest validation loss (metrics of Section~\ref{sec:pretrain-metrics}).
We report numerical values using runs on a seed that is common to all models.

\begin{figure}[t]
    \centering
    \includegraphics{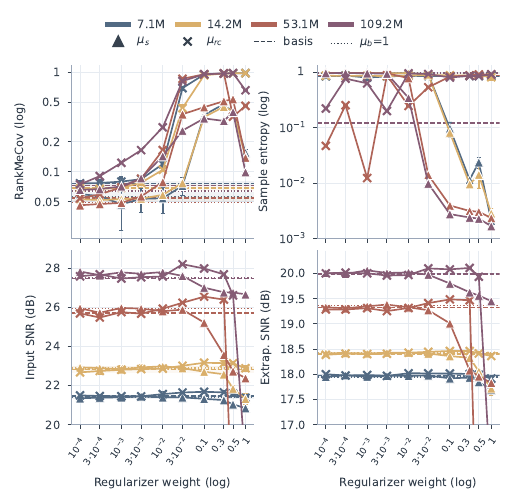}
    \caption{\textbf{Pretraining results.} Validation metrics at the best epoch versus the regularizer weight, for the four model sizes (color; $d = 256$, $320$, $512$ and $640$).
    Triangles: sample entropy ($\mu_s$, with $\mu_b = 1$); crosses: RankMeCov ($\mu_{rc}$).
    Dashed: basis; dotted: batch entropy only ($\mu_b = 1$), in the color of the size.
    Top: effective rank (RankMeCov, Eq.~\eqref{eq:rankme-cov}) (left), and sample entropy $\mathcal{H}_s$ (right).
    Bottom: reconstruction SNR on input (left) and extrapolated (right) channels.
    $7.1$M and $14.2$M: mean $\pm$ SD over $3$ pretraining seeds; $53.1$M and $109.2$M: one seed.}
    \label{fig:size_comparison}
\end{figure}

\subsubsection{Reconstruction improves with model size}
Basis reconstruction improves at every size step (Figure~\ref{fig:size_comparison}, bottom).
The extrapolated SNR is $17.96$, $18.42$, $19.33$ and $19.99$dB from $7.1$M to $109.2$M.
The input SNR is $21.45$, $23.00$, $25.71$ and $27.48$dB.
The input channels gain more than the extrapolated ones: $+6.0$dB against $+2.0$dB over the whole range.
Model size and training data grow together.
The two effects are therefore not separated.

\subsubsection{Sample entropy drops sharply at a size-dependent weight}
Sample entropy drops by two orders of magnitude over a narrow range of $\mu_s$ (Figure~\ref{fig:size_comparison}, top right).
At $7.1$M and $14.2$M it falls from $0.92$ at $\mu_s = 3\times10^{-2}$ to $0.09$ at $\mu_s = 0.1$.
At $53.1$M it falls ten times earlier, from $0.79$ at $\mu_s = 10^{-2}$ to $0.01$ at $\mu_s = 3\times10^{-2}$.
The $109.2$M basis already has a low sample entropy ($0.12$, against $0.80$ to $0.89$ for the smaller sizes).
Batch entropy alone raises its sample entropy to $0.97$.
Past the collapse, RankMeCov rises from $0.05$--$0.07$ to a peak of $0.40$--$0.54$ at $\mu_s = 0.3$ or $0.5$.
It falls back to $0.10$--$0.15$ at $\mu_s = 1$.

\subsubsection{Sample entropy costs reconstruction only past the collapse}
Up to $\mu_s = 10^{-2}$, sample entropy stays within $0.08$dB of basis on extrapolated channels at every size.
Past the collapse it costs reconstruction.
The cost does not grow monotonically with size.
At $\mu_s = 0.3$ the extrapolated SNR loses $0.02$, $0.07$, $1.25$ and $0.36$dB against the basis of the same size.
At $\mu_s = 1$ it loses $0.32$, $0.61$, $1.50$ and $0.54$dB.
The $53.1$M model pays the most.

\subsubsection{RankMeCov reaches full rank without a reconstruction cost, up to $\mu_{rc} = 0.3$}
With the RankMeCov regularizer, RankMeCov reaches $0.93$ or more at $\mu_{rc} = 0.1$ and $0.3$ for every size (Figure~\ref{fig:size_comparison}, top left).
At these weights the extrapolated SNR is $0.05$ to $0.16$dB above basis.
At large weights the two larger models diverge.
The $53.1$M runs at $\mu_{rc} = 0.5$ and $1$ and the $109.2$M run at $\mu_{rc} = 1$ reach their lowest validation loss at the first epoch.
They end training with an extrapolated SNR of $10.3$, $8.0$ and $11.7$dB.
The $109.2$M run at $\mu_{rc} = 0.5$ trains normally ($0.06$dB below basis).
The two smaller models stay within $0.08$dB of basis up to $\mu_{rc} = 1$.

\subsection{Compute cost of the regularizers}
\label{sec:cost}

The regularizers add at most a few percent to the compute cost of pretraining, measured in GPU-hours (Figure~\ref{fig:gpuh_vs_size}).
At $7.1$M and $14.2$M the median overhead is $3.8$\% and $4.3$\% for sample entropy, and $2.7$\% and $2.8$\% for RankMeCov.
At $53.1$M and $109.2$M it is $1.0$\% and $0.4$\% for sample entropy, and $2.8$\% and $-0.3$\% for RankMeCov.
The two larger sizes have one seed.
The $53.1$M sweep also ran as two jobs, possibly on different nodes.
Their ratios are therefore less reliable than the run-to-run spread suggests.

\subsection{Probing results}
\label{sec:downstream}

\begin{figure}[t]
    \centering
    \includegraphics{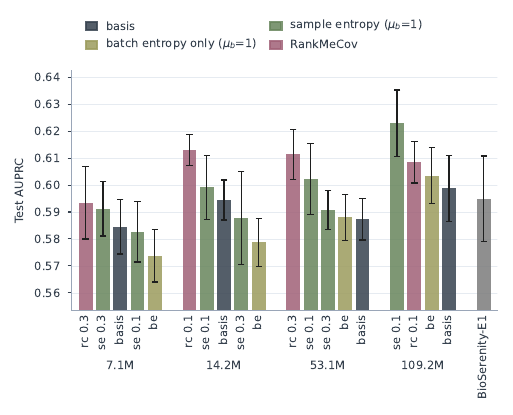}
    \caption{\textbf{Probing results.} Test AUPRC averaged over the $13$ tasks, for each backbone, grouped by model size and sorted by decreasing mean within a size.
    Bars: mean $\pm$ SD over $5$ probing seeds.
    Labels give the regularizer and its weight: basis, no latent regularization; be, batch entropy only; se, sample entropy ($\mu_s$, with $\mu_b = 1$); rc, RankMeCov ($\mu_{rc}$).
    The last bar is BioSerenity-E1 ($9.5$M).}
    \label{fig:downstream_bars}
\end{figure}

For each size we probe five backbones with identical pretraining seeds, each at its epoch of lowest validation loss: basis, batch entropy only, sample entropy at $\mu_s = 0.1$ and $0.3$ (with $\mu_b = 1$), and RankMeCov at $\mu_{rc} = 0.3$ ($7.1$M, $53.1$M) or $0.1$ ($14.2$M, $109.2$M).
No sample-entropy backbone at $\mu_s = 0.3$ is probed at $109.2$M.
Every backbone is probed on the same $13$ tasks (Table~\ref{tab:downstream-tasks}) with $5$ probing seeds.
The score is the test AUPRC of each task, averaged over the tasks for each probing seed.
We report its mean $\pm$ SD over the seeds (Figure~\ref{fig:downstream_bars}, Table~\ref{tab:downstream-auprc}).
Differences to basis are paired by seed.
We also probe BioSerenity-E1~\cite{bettinardiBioSerenityE1SelfsupervisedEEG2025} with the same protocol, on the same tasks and seeds.
BioSerenity-E1 has $9.5$M backbone parameters.
It was pretrained on $4{,}000$ hours of EEG on a fixed montage of $16$ channels of the 10--20 system.
Its inputs are therefore restricted to these $16$ channels and to windows of $16$\,s.

\begin{table}[t]
    \centering
    \caption{\textbf{Pretraining and probing results.} Pretrain: extrapolated SNR and RankMeCov, on the validation set at the best pretraining epoch, mean $\pm$ SD over the $3$ pretraining seeds of the configuration at $7.1$M and $14.2$M (one seed at $53.1$M and $109.2$M).
    Probing: test AUPRC and balanced accuracy (BAcc) of one pretraining seed of each backbone, averaged over the $13$ tasks, mean $\pm$ SD over $5$ probing seeds.
    Multiclass scores are macro-averaged over the classes.
    $\mu_b$: batch entropy alone; $\mu_s$: sample entropy (with $\mu_b = 1$); $\mu_{rc}$: RankMeCov.
    BioSerenity-E1 ($9.5$M) has no pretraining metric.
    The largest value of each column and size is in bold.}
    \label{tab:downstream-auprc}
    \setlength{\tabcolsep}{2.0pt}
    \begin{tabular}{@{}llcccc@{}}
    \toprule
    \multicolumn{2}{c}{\textbf{Backbone}} & \multicolumn{2}{c}{\textbf{Pretrain}} & \multicolumn{2}{c}{\textbf{Probing}} \\
    \cmidrule(lr){1-2} \cmidrule(lr){3-4} \cmidrule(lr){5-6}
    \textbf{Size} & \textbf{Config} & \begin{tabular}[c]{@{}c@{}}\textbf{SNR}\\\textbf{(dB)}\end{tabular} & \begin{tabular}[c]{@{}c@{}}\textbf{RankMe}\\\textbf{Cov}\end{tabular} & \textbf{AUPRC} & \textbf{BAcc} \\
    \midrule
    7.1M & $\mu_b=1$ & $17.95\!\pm\! 0.03$ & $0.06\!\pm\! 0.01$ & $0.57\!\pm\! 0.01$ & $0.54\!\pm\! 0.00$ \\
     & $\mu_s=0.1$ & $17.92\!\pm\! 0.03$ & $0.37\!\pm\! 0.03$ & $0.58\!\pm\! 0.01$ & $\mathbf{0.56\!\pm\! 0.01}$ \\
     & $\mu_s=0.3$ & $17.94\!\pm\! 0.02$ & $0.48\!\pm\! 0.01$ & $0.59\!\pm\! 0.01$ & $0.55\!\pm\! 0.01$ \\
     & $\mu_{rc}=0.3$ & $\mathbf{18.00\!\pm\! 0.03}$ & $\mathbf{0.97\!\pm\! 0.00}$ & $\mathbf{0.59\!\pm\! 0.01}$ & $0.55\!\pm\! 0.01$ \\
     & basis & $17.98\!\pm\! 0.02$ & $0.08\!\pm\! 0.00$ & $0.58\!\pm\! 0.01$ & $0.55\!\pm\! 0.01$ \\
    \midrule
    14.2M & $\mu_b=1$ & $18.42\!\pm\! 0.01$ & $0.05\!\pm\! 0.00$ & $0.58\!\pm\! 0.01$ & $0.55\!\pm\! 0.01$ \\
     & $\mu_s=0.1$ & $18.36\!\pm\! 0.03$ & $0.36\!\pm\! 0.00$ & $0.60\!\pm\! 0.01$ & $\mathbf{0.56\!\pm\! 0.01}$ \\
     & $\mu_s=0.3$ & $18.33\!\pm\! 0.01$ & $0.45\!\pm\! 0.01$ & $0.59\!\pm\! 0.02$ & $0.56\!\pm\! 0.01$ \\
     & $\mu_{rc}=0.1$ & $\mathbf{18.46\!\pm\! 0.02}$ & $\mathbf{0.93\!\pm\! 0.01}$ & $\mathbf{0.61\!\pm\! 0.01}$ & $0.55\!\pm\! 0.01$ \\
     & basis & $18.40\!\pm\! 0.01$ & $0.07\!\pm\! 0.00$ & $0.59\!\pm\! 0.01$ & $0.55\!\pm\! 0.00$ \\
    \midrule
    53.1M & $\mu_b=1$ & $19.36$ & $0.05$ & $0.59\!\pm\! 0.01$ & $0.56\!\pm\! 0.01$ \\
     & $\mu_s=0.1$ & $19.01$ & $0.45$ & $0.60\!\pm\! 0.01$ & $\mathbf{0.56\!\pm\! 0.01}$ \\
     & $\mu_s=0.3$ & $18.08$ & $0.51$ & $0.59\!\pm\! 0.01$ & $0.55\!\pm\! 0.01$ \\
     & $\mu_{rc}=0.3$ & $\mathbf{19.47}$ & $\mathbf{0.98}$ & $\mathbf{0.61\!\pm\! 0.01}$ & $0.56\!\pm\! 0.01$ \\
     & basis & $19.33$ & $0.05$ & $0.59\!\pm\! 0.01$ & $0.55\!\pm\! 0.01$ \\
    \midrule
    109.2M & $\mu_b=1$ & $19.99$ & $0.06$ & $0.60\!\pm\! 0.01$ & $0.56\!\pm\! 0.01$ \\
     & $\mu_s=0.1$ & $19.80$ & $0.34$ & $\mathbf{0.62\!\pm\! 0.01}$ & $\mathbf{0.58\!\pm\! 0.01}$ \\
     & $\mu_{rc}=0.1$ & $\mathbf{20.08}$ & $\mathbf{0.95}$ & $0.61\!\pm\! 0.01$ & $0.58\!\pm\! 0.01$ \\
     & basis & $19.99$ & $0.07$ & $0.60\!\pm\! 0.01$ & $0.56\!\pm\! 0.01$ \\
    \midrule
    \multicolumn{2}{l}{BioSerenity-E1} & -- & -- & $0.59\!\pm\! 0.02$ & $0.56\!\pm\! 0.01$ \\
    \bottomrule
\end{tabular}

\end{table}

\subsubsection{A regularized backbone is the best at every size}
The best backbone of every size is regularized: RankMeCov at $7.1$M (close to sample entropy at $\mu_s = 0.3$, $0.593$ against $0.591$), $14.2$M and $53.1$M, and sample entropy at $\mu_s = 0.1$ at $109.2$M.
RankMeCov is above basis at every size: $+0.009$, $+0.018$, $+0.024$ and $+0.010$ AUPRC, in $4$, $5$, $4$ and $3$ of the $5$ seeds.
The best AUPRC is $0.593$, $0.613$, $0.611$ and $0.623$, against $0.585$, $0.594$, $0.587$ and $0.599$ for basis.

\subsubsection{The sample-entropy gain grows with size}
At $\mu_s = 0.1$, sample entropy gains $-0.002$, $+0.005$, $+0.015$ and $+0.024$ AUPRC over basis from $7.1$M to $109.2$M.
At $109.2$M it is above basis on $12$ of the $13$ tasks.
At $\mu_s = 0.3$ the difference changes sign across sizes ($+0.007$, $-0.007$, $+0.003$).
Batch entropy alone gains at most $0.005$.

\subsubsection{Comparison with BioSerenity-E1}
BioSerenity-E1 reaches $0.595 \pm 0.016$ AUPRC.
This is level with the best $7.1$M backbone ($0.593$) and with basis at $14.2$M ($0.594$).
The best backbone of each larger size is above BioSerenity-E1, by $0.018$ at $14.2$M, $0.016$ at $53.1$M and $0.028$ at $109.2$M.
BioSerenity-E1 sees only $16$ channels and $16$\,s windows.
The comparison therefore mixes the pretraining with the input range.

\subsubsection{Effect sizes}
The differences to basis are small against the seed spread.
Only RankMeCov at $14.2$M is above basis in all $5$ seeds with a mean difference larger than its SD.
Each backbone has one pretraining seed.
The pretraining-seed variance is therefore not in these error bars.
Neither is the sampling variance of the test sets, which are fixed.

\subsection{Comparison with public models on NeuralBench}\label{sec:neuralbench}
\begin{figure}[t]
    \centering
    \includegraphics[width=\columnwidth]{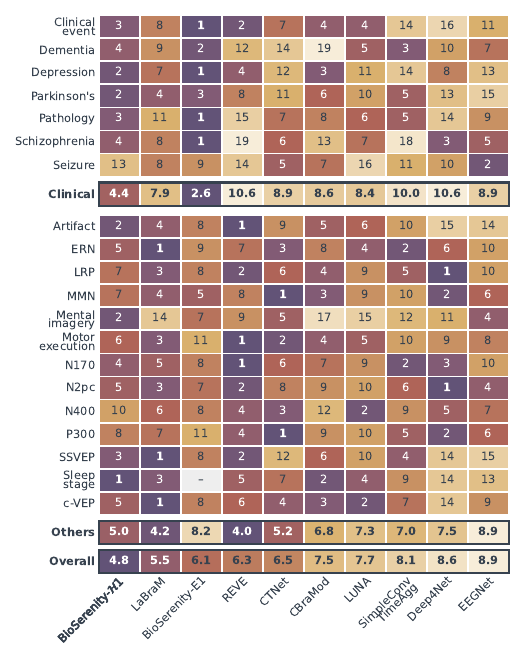}
    \caption{\textbf{NeuralBench comparison.} Rank of the top-$10$ models on $20$ tasks following the protocol of NeuralBench v0.2.2.
    Three average ranks are reported: Over the $7$ clinical tasks (Clinical); Over the $13$ other tasks (Others); Over all tasks (Overall).
    Models are sorted horizontally by increasing average rank.
    BioSerenity-E1 has no sleep-staging run.
    Details in Section~\ref{sec:neuralbench-setup} and Appendix~\ref{app:neuralbench}.}
    \label{fig:neuralbench}
\end{figure}

We call BioSerenity-$\mathcal{H}$1 the $109.2$M backbone with sample entropy at $\mu_s = 0.1$ ($\mu_b = 1$).
We compare it with BioSerenity-E1 and with the $17$ public models of the NeuralBench leaderboard on $20$ tasks (Section~\ref{sec:neuralbench-setup}).
All models follow the leaderboard protocol of NeuralBench: end-to-end fine-tuning, with a linear head on the averaged patch embeddings.
We run this protocol for BioSerenity-$\mathcal{H}$1 and BioSerenity-E1.
The scores of the $17$ public models are taken from the leaderboard.
On each task, the models are ranked by their mean score over $3$ seeds.
BioSerenity-E1 cannot run sleep staging.
Its average ranks are therefore over its $19$ other tasks.
Fig.~\ref{fig:neuralbench} shows the ranks of the $10$ models with the best average rank.
All $19$ models are shown in Fig.~\ref{fig:neuralbench-all}.
Their scores are given in Table~\ref{tab:neuralbench-scores}.

\subsubsection{BioSerenity-$\mathcal{H}$1 has the best overall average rank}
BioSerenity-$\mathcal{H}$1 has an average rank of $4.8$, against $5.5$ for LaBraM, $6.1$ for BioSerenity-E1, $6.3$ for REVE and $6.5$ for CTNet.
On the $13$ other tasks, it is third, with an average rank of $5.0$, against $4.0$ for REVE and $4.2$ for LaBraM.
It is first on sleep staging ($75.2$\% balanced accuracy, against $72.9$\% for CBraMod).
It is second on depression ($90.3$\%, against $91.2$\% for BioSerenity-E1), on Parkinson's disease ($74.1$\%, against $77.2$\% for BIOT), on artifacts (macro F1 $0.532$, against $0.539$ for REVE) and on mental imagery ($30.3$\%, against $33.1$\% for ShallowFBCSPNet).
It is third on clinical events, pathology and SSVEP, fourth on dementia, schizophrenia and N170, fifth on c-VEP, ERN and N2pc, sixth on motor execution, seventh on LRP and MMN, eighth on P300, tenth on N400 and thirteenth on seizure detection.
On SSVEP, its third rank hides a large gap to the first model ($83.7$\%, against $96.5$\% for LaBraM).

\subsubsection{BioSerenity-E1 has the best clinical average rank}
On the $7$ clinical tasks, BioSerenity-E1 has an average rank of $2.6$, against $4.4$ for BioSerenity-$\mathcal{H}$1, $7.9$ for LaBraM, $8.4$ for LUNA and $8.6$ for CBraMod.
It is first on clinical events (macro F1 $0.564$, against $0.547$ for REVE), on depression ($91.2$\%, against $90.3$\% for BioSerenity-$\mathcal{H}$1), on pathology ($82.1$\%, against $81.8$\% for BENDR) and on schizophrenia ($73.5$\%, against $72.9$\% for ATCNet).
On the $12$ other tasks it runs, its average rank is $8.2$.
Its largest gaps to BioSerenity-$\mathcal{H}$1 are on SSVEP ($30.0$\%, against $83.7$\%) and c-VEP ($60.0$\%, against $79.7$\%).
BioSerenity-E1 is limited to a fixed montage of $16$ channels of the 10--20 system.
Task channels outside this montage are dropped.
It therefore cannot run the sleep tasks recorded on Fpz-Cz and Pz-Oz, sleep staging among them.
Its pretraining data are clinical EEG only, with no sleep or polysomnography corpus~\cite{bettinardiBioSerenityE1SelfsupervisedEEG2025}.
They include the training sets of the three TUH corpora behind the pathology, clinical event and artifact tasks, without their test sets.
The pretraining data of BioSerenity-$\mathcal{H}$1 contain the unlabeled test recordings of two clinical tasks, clinical events and pathology.
Without them, BioSerenity-$\mathcal{H}$1 keeps the best overall average rank, with a smaller lead over LaBraM (Appendix~\ref{app:neuralbench}).
BioSerenity-E1 keeps the best clinical average rank.

\subsubsection{BioSerenity-$\mathcal{H}$1 has the most stable ranks across tasks}
Over the $20$ tasks, the ranks of BioSerenity-$\mathcal{H}$1 have a standard deviation of $3.0$, the lowest of the ten models with the best average rank.
It is $3.5$ for LaBraM and BioSerenity-E1 (over its $19$ tasks), $3.7$ for CTNet and $5.2$ for REVE.
The worst rank of BioSerenity-$\mathcal{H}$1 is $13$, on seizure detection ($77.7$\%, against $85.5$\% for BDTCN).
The six best models on this task are supervised architectures trained from scratch.
The best foundation model on it, CBraMod, is seventh.
The worst rank of BioSerenity-E1 is $11$, on motor execution and P300.
The worst rank of the next foundation models is $14$ for LaBraM, on mental imagery, $16$ for LUNA, on seizure detection, and $19$ for REVE and CBraMod.
REVE is first on three tasks (artifacts, motor execution and N170).
Yet it is $12$th on dementia, $15$th on pathology and last on schizophrenia.

\subsubsection{The margins are small against the seed spread}
On several tasks, the score of BioSerenity-$\mathcal{H}$1 is within one seed SD of its neighbors in the ranking.
On Parkinson's disease, it scores $74.1 \pm 3.5$\% against $73.8 \pm 2.7$\% for BioSerenity-E1 and $73.1 \pm 4.7$\% for LaBraM.
On schizophrenia, it scores $68.3 \pm 4.9$\% against $67.6 \pm 5.5$\% for EEGNet.
The ranks do not account for this spread.

\subsection{Embedding space study}\label{sec:embedding-results}
We study the embedding space of the $109.2$M backbone with sample entropy at $\mu_s = 0.1$ ($\mu_b = 1$), the best probed backbone overall ($0.623$ AUPRC, Section~\ref{sec:downstream}), against the $109.2$M basis, the $109.2$M RankMeCov backbone at $\mu_{rc} = 0.1$ and an untrained copy of each, with the readouts of Section~\ref{sec:embedding-analysis}.
Each readout is computed once, on one sample of patches and one pretraining run per backbone.
The values are therefore descriptive, without confidence intervals.
\begin{figure}[!t]
    \centering
    \begin{subfigure}{\columnwidth}
        \centering
        \includegraphics{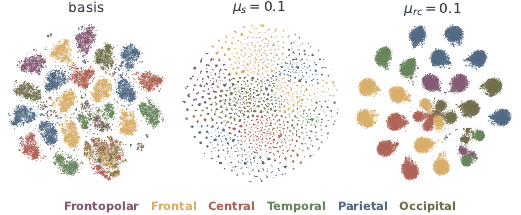}
        \caption{t-SNE maps of the embeddings of 109.2M parameter models.
        Color: scalp region of the patch channel.}
        \label{fig:embedding-tsne}
    \end{subfigure}
    \begin{subfigure}{\columnwidth}
        \centering
        \includegraphics{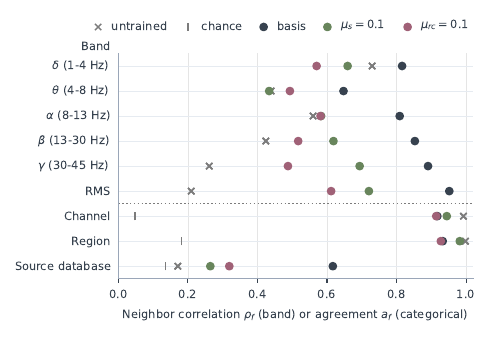}
        \caption{Neighbor correlation $\rho_f$ (Eq.~\eqref{eq:neighbor-correlation}) of the relative band powers and RMS of the input patches,
        and neighbor agreement $a_f$ of their channel,
        scalp region and source database,
        with its chance level.
        Crosses: the same backbones untrained.}
        \label{fig:embedding-neighbours}
    \end{subfigure}
    \caption{\textbf{Embedding space analysis.} Embeddings of $50{,}000$ patches of $433$ test records by the $109.2$M basis, sample entropy ($\mu_s = 0.1$) and RankMeCov ($\mu_{rc} = 0.1$) backbones.
    (a) 2D t-SNE maps of the embeddings.
    (b) Neighbor correlation analysis: how much the nearest neighbors in the embedding space share the properties of the input patches.}
    \label{fig:embeddings}
\end{figure}

\subsubsection{Pretraining groups patches by their spectral content}
All three trained backbones put patches of similar high-frequency content and amplitude closer than the untrained backbone does (Fig.~\ref{fig:embedding-neighbours}, values in Table~\ref{tab:embedding-neighbours}).
From the untrained backbone to $\mu_s = 0.1$ and basis, the neighbor correlation of the $\gamma$ power rises from $0.26$ to $0.69$ and $0.89$.
That of the RMS rises from $0.21$ to $0.72$ and $0.95$.
The untrained backbone already groups patches by their $\delta$ power ($0.73$).

\subsubsection{Clustering weakens the spectral grouping}
Basis has the highest neighbor correlation in every band, from $0.65$ for $\theta$ to $0.95$ for the RMS, against $0.43$ to $0.72$ for $\mu_s = 0.1$.
For the $\delta$ power, $\mu_s = 0.1$ is below the untrained backbone ($0.66$ against $0.73$).
Neighbors of basis also share the source database more often ($62$\% of cases, against $26$\% for $\mu_s = 0.1$ and $17$\% untrained, chance $14$\%).
The t-SNE maps show the difference (Fig.~\ref{fig:embedding-tsne}).
The basis embeddings form one large group for most channels and one group that mixes channels.
Those of $\mu_s = 0.1$ form many small, tight groups, each of one channel.

\subsubsection{Sample entropy keeps more spectral structure than RankMeCov}
At the same weight, $\mu_s = 0.1$ keeps more of the spectral grouping than $\mu_{rc} = 0.1$ (Fig.~\ref{fig:embedding-neighbours}).
Its neighbor correlation is higher for the $\delta$ ($0.66$ against $0.57$), $\beta$ ($0.62$ against $0.52$) and $\gamma$ power ($0.69$ against $0.49$), and for the RMS ($0.72$ against $0.61$).
It is equal for the $\alpha$ power ($0.58$).
It is lower only for the $\theta$ power ($0.43$ against $0.49$).
The weaker spectral grouping is thus not specific to clustering.
The effective-rank regularizer weakens it more.

\subsubsection{The channel structure comes from the positional encoding}
Neighbors share the channel of the patch in $99$\% of cases for the untrained backbone (chance $5$\%).
This share drops to $92$\% and $94$\% for basis and $\mu_s = 0.1$.
Neighbors share the scalp region of the patch in $100$\% of cases untrained (chance $18$\%).
This share drops to $93$\% and $98$\% for the trained backbones.
The electrode position is thus encoded before any training, by the 4D positional encoding.
Pretraining loosens it slightly in favor of the signal content.

\section{Discussion}\label{sec:discussion}

\subsection{Interpretation}\label{sec:disc-interpretation}

\subsubsection{Effective rank does not explain the probing gains}
Raising the effective rank is not sufficient to improve probing performance.
At $109.2$M, the sample-entropy backbone has an effective rank (RankMeCov) of $0.34$, against $0.95$ for the RankMeCov-regularized backbone.
Yet it has the higher AUPRC ($0.623$ against $0.609$).
At $14.2$M and $53.1$M, the rank is higher at $\mu_s = 0.3$ than at $\mu_s = 0.1$.
The AUPRC is lower, however.
This agrees with reports that the effective rank is informative but not a sufficient predictor of downstream performance~\cite{agrawalAlphaReQAssessingRepresentation2022,thilakLiDARSensingLinear2024}.
The two regularizers thus act through different mechanisms.
RankMeCov spreads the variance over all directions.
The clustering loss concentrates each embedding on few components and changes which patches are neighbors.

\subsubsection{The clustering loss reorganizes the embedding space}
The basis embeddings are dominated by amplitude and spectral content.
The neighbor correlation of the RMS reaches $0.95$.
Neighbors share the source database in $62$\% of cases, against $14$\% by chance.
Amplitude and spectral shape depend on the acquisition system and on the preprocessing of each database.
Part of this structure therefore likely encodes the recording setup rather than the physiology.
The clustering loss reduces the database agreement to $26$\%, close to the untrained backbone ($17$\%).
A representation less tied to the source database may transfer better across hospitals, which is how the proprietary tasks are evaluated.
Our experiments do not test this hypothesis directly.
The batch entropy alone does not reproduce the gain.
The effect thus comes from the concentration of each embedding on few components.
The batch term only keeps this concentration from collapsing onto a single component.

\subsubsection{Spectral content is learned within a channel structure}
The channel identity dominates the neighborhoods of every backbone.
Neighbors share the channel of a patch in $99$\% of cases for the untrained backbone, against $5$\% by chance.
They do so in $92$\% and $95$\% of cases for basis and $\mu_s = 0.1$.
This structure comes from the 4D positional encoding, which is added to every patch embedding before any training.
Within this structure, pretraining orders the patches by their signal content.
From the untrained backbone to $\mu_s = 0.1$ and basis, the neighbor correlation rises from $0.26$ to $0.69$ and $0.89$ for the $\gamma$ power, from $0.26$ to $0.68$ and $0.88$ for the spectral slope, and from $0.21$ to $0.72$ and $0.95$ for the RMS.
The $\delta$ power is the exception.
The untrained backbone already groups patches by it ($0.73$, against $0.66$ at $\mu_s = 0.1$), likely because slow activity dominates the shape of a $1$-second patch.

\subsubsection{Unregularized large models concentrate their embeddings}
The $109.2$M basis has a low sample entropy ($0.12$) without any entropy term, against $0.80$ to $0.89$ for the smaller sizes.
Its RankMeCov is also low ($0.07$).
Its embeddings are therefore peaked on few components shared by most patches, the collapsed regime of Fig.~\ref{fig:batch_embeddings}.
The batch entropy alone raises its sample entropy to $0.97$.
The sample entropy at $\mu_s = 0.1$ spreads the peaks over more components.
The growth of the clustering gain with size may then reflect a growing need for an explicit balance of the components.

\subsubsection{Scale improves reconstruction more than probing performance}
From $7.1$M to $109.2$M, the basis gains $2.0$dB of extrapolated SNR but only $0.014$ AUPRC.
The $53.1$M basis even probes below the $14.2$M basis.
Since model size and pretraining data grow together, the two effects are not separated.
Lower reconstruction error therefore does not translate into better frozen probing, in line with the mixed scaling evidence of EEG foundation models~\cite{hanDIVER1ScalingIntracranial2025,liuEEGFMCompassProgressBenchmarking2026}.
The latent regularizers give a gain of the same order as the whole size range, at a few percent of the pretraining cost.

\subsubsection{The backbone transfers to a public benchmark and to fine-tuning}
On NeuralBench, BioSerenity-$\mathcal{H}$1 ($109.2$M) ranks first on average among $19$ models, with a protocol it was not selected for: end-to-end fine-tuning, a linear head on the averaged patch embeddings, and other splits and preprocessing.
Its advantage is thus not tied to our frozen probing with an attention head.
It is strongest on the clinical diagnosis tasks (depression, Parkinson's disease, pathology, dementia, schizophrenia), on clinical events, on artifacts and on sleep staging, in line with a pretraining data made of clinical and sleep EEG.
Seizure detection is the exception, where it ranks $13$th and every foundation model ranks below six supervised architectures trained from scratch.
It is weakest on N400, P300, LRP, MMN and motor execution, tasks of healthy subjects in experimental paradigms, absent from our pretraining data.
The event-related potential tasks also need a fine temporal resolution.
Their components peak a few hundred milliseconds after the event, within $1$-second epochs that are a single patch for BioSerenity-$\mathcal{H}$1.
Its ranks also vary less across tasks than those of the public foundation models.

\subsection{Limitations}\label{sec:limitations}
Model size, pretraining data and learning rate change together across sizes.
The composition of the pretraining data also changes with its size.
Public EEG falls from $10.6$\% of the hours at $5$kh to $2.5$\% at $21$kh and $1.5$\% at $36$kh, below its $20$\% target.
Proprietary sleep rises from $37.4$\% at $5$kh to $52.8$\% at $21$kh, above its $30$\% target.
It is $45.2$\% at $36$kh.
The $53.1$M model trains on the most sleep-heavy data of the four sizes.
The size trends thus mix the effects of capacity, data volume, data composition and optimization.
Only five backbones per size are probed, selected on pretraining metrics.
A fixed $\mu_s$ does not sit at the same point of the sample-entropy collapse for every size.
Setting $\mu_s$ relative to this collapse point, or combining it with RankMeCov, remains to be tested.
The backbones are compared with a single frozen probing head and an AUPRC averaged over heterogeneous tasks.
Five of the $13$ tasks use proprietary recordings, which limits reproducibility.
The pretraining data contain unlabeled recordings of the TUH Abnormal and TUH Events corpora.
Their evaluation sets are test sets of the TUAB probing task and of two NeuralBench tasks.
On NeuralBench, the lead of BioSerenity-$\mathcal{H}$1 over the public models, larger on the clinical tasks, may come from its clinical and sleep pretraining data rather than from its architecture.
The clinical lead of BioSerenity-E1 may come from its pretraining data in the same way.
They are clinical EEG only, with the training sets of three TUH corpora that NeuralBench uses as tasks~\cite{bettinardiBioSerenityE1SelfsupervisedEEG2025}.
BioSerenity-E1 also has a narrower scope than BioSerenity-$\mathcal{H}$1.
Its fixed $16$-channel montage excludes sleep staging.
Its pretraining data contain no sleep corpus.
The embedding analysis covers only the $109.2$M size and one weight of each regularizer.
On NeuralBench, BioSerenity-$\mathcal{H}$1 is evaluated on $20$ tasks in five of the eight categories.
Its rank on the cognitive, internal state and phenotyping tasks is unknown.

\subsection{Future work}\label{sec:future-work}
\subsubsection{Channel identity in the clusters}
The clusters formed by the clustering loss each hold patches with neighbors of the same channel.
This structure is set by the positional encoding before any training.
Pretraining only slightly loosens the channel structure in favor of the signal content.
The clustering loss keeps more of the channel structure and less of the spectral grouping than basis.
Clustering the signal content independently of the electrode position, for instance by applying the loss to embeddings from which the positional component is removed, is a natural next step.
\subsubsection{Discrete codes}
The near one-hot embeddings define a discrete code of each patch learned end-to-end.
Relating these codes to clinical EEG waveforms or to physiological states such as sleep stages would make the representation interpretable.
They could then serve as discrete inputs for language-model-style EEG modeling~\cite{jiangNeuroLMUniversalMultitask2025}.

\section{Conclusion}\label{sec:conclusion}

We introduced BioSerenity-$\mathcal{H}$1, a family of EEG foundation models pretrained by masked reconstruction with an entropy-based deep clustering regularizer on the patch embeddings.
From $7.1$M to $109.2$M parameters, reconstruction alone yields embeddings of low effective rank.
The clustering loss corrects this at a few percent of the pretraining cost.
It also reorganizes the latent space into many small, tight groups, less tied to the amplitude and source database of a patch.
On $13$ downstream tasks, a regularized backbone gives the best frozen probing at every size.
The gain of the clustering loss grows with model size, up to $+0.024$ AUPRC at $109.2$M.
This gain does not follow the effective rank.
It remains small against the probing-seed spread.
On the $20$ tasks of NeuralBench, the largest clustering-regularized backbone has the best average rank of $19$ models, with an average rank of $4.8$ against $5.5$ for the next model, LaBraM.
On the $7$ clinical tasks, its average rank of $4.4$ is second to BioSerenity-E1 ($2.6$).
It also ranks first on sleep staging.
Latent regularization is thus a low-cost complement to the scale of EEG foundation models.

\section*{Acknowledgment}\label{sec:acknowledgment}
This project was provided with computing HPC and storage resources by GENCI at IDRIS thanks to the grants 2026-A0210316909 and 2025-A0210316909 on the supercomputer Jean Zay's H100 partition.

\section*{Ethics statement}\label{sec:ethics}
This study is a retrospective, non-interventional analysis of existing EEG data; no participant was recruited or contacted for it.
The proprietary recordings come from clinical databases in France and the United States, and were processed in accordance with applicable data protection regulations before analysis.
The study complied with the Declaration of Helsinki, the EU General Data Protection Regulation (GDPR) and the French Data Protection Act.
For French datasets, patients were informed of the use of their data for research, in accordance with applicable French regulations.
Data were processed under the French Data Protection Authority (CNIL) reference methodology MR-004, and the project is listed in the Health Data Hub public directory (project no.~F20221123095651).
Under French law, retrospective research on existing data does not require ethics committee review.
For US datasets, the study protocol was reviewed and approved by an Institutional Review Board.
Data were de-identified before analysis in accordance with the HIPAA Safe Harbor method.

\bibliography{IEEEtran_control,main}
\bibliographystyle{IEEEtran}

\onecolumn
\raggedbottom
\appendix
\setcounter{figure}{0}
\setcounter{table}{0}
\renewcommand\thefigure{A.\arabic{figure}}
\renewcommand\thetable{A.\arabic{table}}
\renewcommand\theHfigure{appendix.\thefigure}
\renewcommand\theHtable{appendix.\thetable}

\subsection{Model details}\label{app:model-details}

\begin{figure}[H]
    \centering
    \includegraphics[width=\linewidth]{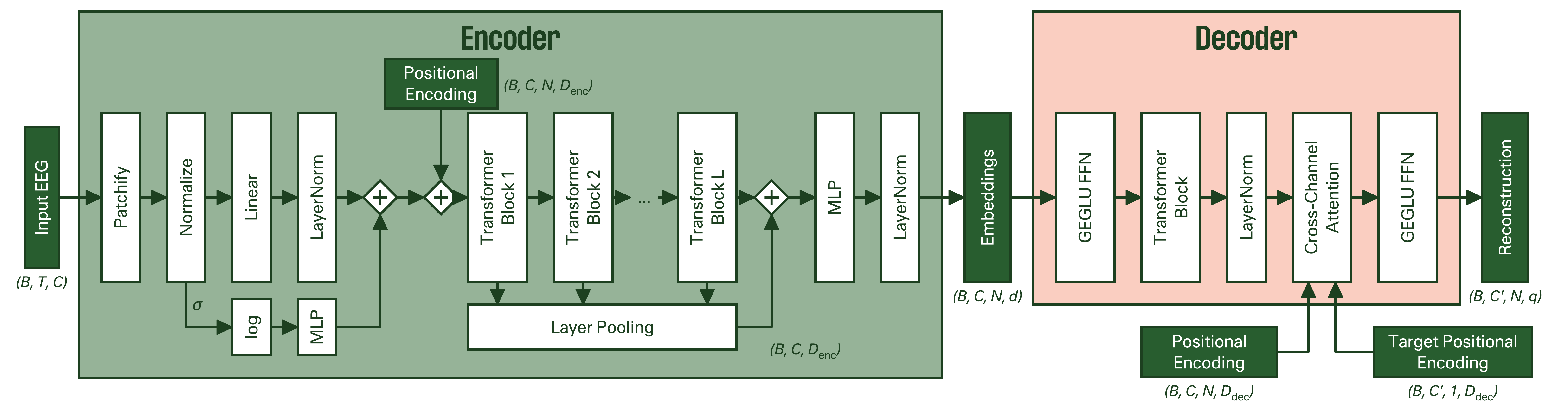}
    \caption{\textbf{Model details.} Layers with tensor shapes: batch $B$, input samples $T$, channels $C$, patches $N$, target channels $C'$, encoder layers $L$.
    $D_{enc}$, $d$ and $D_{dec}$ are the encoder, embedding and decoder widths, and $q$ the size of the reconstructed log-spectrum.
    The patch amplitude $\sigma$ from the normalization is log-transformed, embedded by an MLP and added to the patch embedding.
    The decoder's cross-channel attention takes the positional encodings of the input and target channels.}
    \label{fig:model_details}
\end{figure}

\paragraph{4D Positional Encoding}\label{sec:pos-encoding}
The 4D positional encoding is similar to the one used in REVE \citeapp{ouahidiREVEFoundationModel2025}, with the notable difference that the basis vectors are learnable rather than fixed.

Let $\mbp=(p_x,p_y,p_z,p_t)\in\R^4$ denote the spatio-temporal coordinate of a patch.
The spatial coordinates $(p_x,p_y,p_z)$ are obtained from a position bank, mapping channel names to the 3D positions of the 10-05 system on a unit sphere, as given by the eeg\_positions package\footnote{\url{https://github.com/sappelhoff/eeg_positions}}.
During pretraining, these positions are perturbed with noise (Section~\ref{sec:position-noise}).
The time component $p_t$ is the index of the patch in the segment minus the median index, so that it lies in the same range as the spatial components.
The positional encoding vector $\mbp_e\in\R^{D_{\text{enc}}}$ is computed as the sum of a non-linear and a Fourier-based transform of $\mbp$:
\begin{equation}
    \mbp_e = \mathrm{LN}\left(\mbf_\text{pe}(\mbp) + \mbf_\text{nl}(\mbp)\right),
\end{equation}
with
\begin{equation}
    \mbf_\text{nl}(\mbp)=\text{MLP}(\mbp),\quad \mbf_\text{pe}(\mbp)=\left[\sin\left(\mbp^\top \boldsymbol{\omega} \right), \cos\left( \mbp^\top\boldsymbol{\omega}\right) \right]^\top.
\end{equation}
The Fourier basis $\boldsymbol{\omega} \in \mathbb{R}^{4\times (D_{enc}/2)}$ is learnable.
This is unlike REVE, where a fixed Cartesian grid of $n_\text{freq}^4$ frequencies is used and the output encoding truncated to $D_{enc}$.

\paragraph{Masking}
During pretraining, $70$\% of the valid patches of each segment, over all its channels, are hidden at random.
The ratio is constant from the first epoch and the same at the four sizes.
Each segment keeps $\mathrm{round}(0.3\,n_v)$ visible patches, at least one, where $n_v$ is its number of valid patches.
Padded patches are never drawn, so padding does not lower the masking ratio.
Every time index with valid data keeps at least one visible patch, so the cross-channel attention of the decoder always has a key.
Only the visible patches enter the encoder, which thus processes about $30$\% of the patches.
In the decoder, a shared learned mask vector is added to the positional embedding of the query of every hidden patch, as in MAE and REVE~\citeapp{ouahidiREVEFoundationModel2025}.
The queries of the visible patches do not get it.
Every valid patch, visible or hidden, is a reconstruction target (Eq.~\eqref{eq:rec-loss}).
The random draw is seeded with the index of the batch, so a given batch gets the same mask at every epoch.

\paragraph{Initialization}
Linear layers keep the PyTorch default initialization: weights and biases are drawn uniformly in $\pm 1/\sqrt{n_{\mathrm{in}}}$, where $n_{\mathrm{in}}$ is the input width of the layer.
Layer normalizations start with a unit scale and a zero bias.
The learned query of the layer pooling and the mask vector of the decoder are drawn from $\mathcal{N}(0, 0.02^2)$.
The learnable Fourier basis $\boldsymbol{\omega}$ of the positional encoding is drawn from $\mathcal{N}(0, 3^2)$.
The output layer of the amplitude MLP is initialized at zero (Section~\ref{sec:amplitude}).
The initialization does not depend on the model size.

\subsection{Decoder details}\label{app:decoder}
The decoder reconstructs every patch from the channels that are visible at the same time index.
The reconstruction of channel $c$ at patch $n$ is
\begin{equation}\label{eq:decoder-readout}
  \hat{\mby}_{c,n} = R\left(\mbq_{c,n} + \sum_{v\in\mathcal{V}_n} \alpha_{c,v,n}\,\mbz_{v,n}\right) \in \R^{q},
\end{equation}
where $R$ is the reconstruction layer, $\mbq_{c,n}$ the query of the target patch, $\mathcal{V}_n$ the set of channels visible to the encoder at patch $n$, $\mbz_{v,n}\in\R^{D_{dec}}$ the decoder features of the visible patch $(v, n)$, and $\alpha_{c,v,n}$ the attention of the target on that patch.
The features are
\begin{equation}
  \mbz = \mathrm{LN}\left(\mathrm{Transformer}\left(\mathrm{LatentDecoder}(\mbE)\right)\right),
\end{equation}
where the decoder transformer is a single block of joint attention over the visible patches of all channels and time indices, without positional encoding.
The query is
\begin{equation}
  \mbq_{c,n} = \mathrm{MLP}_q\left(\mbp_c + h_{c,n}\,\mathbf{m}\right),
\end{equation}
where $\mbp_c$ is the embedding of the 3D position of electrode $c$, $\mathbf{m}$ the learned mask vector, and $h_{c,n}$ equals $1$ when the encoder did not see the target patch and $0$ otherwise.
The attention is
\begin{equation}
  \alpha_{c,v,n} = \operatorname*{softmax}_{v\in\mathcal{V}_n}\left(\frac{\mbq_{c,n}^{\top}\mbk_{v,n}}{\sqrt{|\mathcal{V}_n|\,D_{dec}}}\right),
\end{equation}
where the key $\mbk_{v,n} = \mbz_{v,n} + \mathrm{MLP}_k(\mbp_{v,n})$ adds to the features an embedding of the 4D position (electrode and time) of the visible patch.
The attention has a single head over the full decoder width, with a dropout of $0.2$ on its weights during training.

The query names an electrode, and whether its patch was hidden, but carries neither the time index nor the content of the patch.
A hidden patch is thus reconstructed only from the visible channels at the same time index.
Its own past and future patches reach it only through the encoder and the decoder transformer, which mix the visible patches across channels and time before this readout.
Visible patches are read out in the same way, with their own channel among the keys.
Because the query is a position, the decoder can reconstruct any electrode with known coordinates, including one absent from the input.
Pretraining, however, only targets the channels of the input.

\subsection{Pretraining details}\label{app:pretraining}

\subsubsection{Balanced datasets}\label{app:balanced-datasets}
Within a category, the hours are spread uniformly across available databases.
A database with too few hours for its share contributes everything it has.
The remainder goes to the larger databases.
When a whole category runs out of data, its missing hours are reassigned to the other categories.
This happens for public EEG, which provides only about $530$h in total.
Its share falls from $10.6$\% of the $5$kh dataset to $1.5$\% of the $36$kh dataset.
The $5$kh and $36$kh datasets are built from an hour budget.
They are nested.
The larger one thus only adds data to the smaller one.
The $21$kh dataset of the $53.1$M model is built from a budget of $600$M patches instead.
It is not nested with the two others.
For instance, it holds $4\,960$h of SHHS, against $4\,542$h in the $36$kh dataset.
It also misses the target mix by more than the two others.
Proprietary sleep makes up $52.8$\% of its hours.
Proprietary EEG makes up $16.8$\%.
All runs are validated and tested on a single $312$h dataset drawn from the separate validation subset.

\subsubsection{Optimizer and learning-rate schedule}\label{app:optimizer}
We use AdamW with $\beta_1=0.9$, $\beta_2=0.95$, weight decay $0.05$.
All model sizes are trained for $20$ epochs with the same effective batch size of $1024$.
Batches mix recordings with different channel counts in order to ensure sufficiently diverse batches and to improve training stability.
Channels are zero-padded to the largest channel count in the batch.
A validity mask removes the padded channels from attention and from the loss.

The peak learning rate is $8\times10^{-4}$ for the $7.1$M, $14.2$M and $53.1$M models and $6.5\times10^{-4}$ for the $109.2$M model (Section~\ref{sec:scaling}).
Over the first half of training the learning rate rises linearly from $50$\% of its peak to the peak.
Over the second half it follows a cosine decay down to $5$\% of the peak.
This learning rate schedule is applied once per epoch.
Gradients are clipped to a global $\ell_2$ norm of $0.5$.

\subsubsection{Learning-rate scaling}\label{app:lr-scaling}
The peak learning rate of the $109.2$M model follows the power law of REVE~\citeapp{ouahidiREVEFoundationModel2025}:
\begin{equation}\label{eq:lr-scaling}
    \eta = \eta_0\Big(\frac{D_{enc}}{D_{enc,0}}\Big)^{-0.9},
\end{equation}
where $\eta$ and $D_{enc}$ are the peak learning rate and the encoder width of the larger model, and $\eta_0 = 8\times10^{-4}$ and $D_{enc,0} = 512$ those of the $53.1$M model.
With $D_{enc} = 640$, Eq.~\eqref{eq:lr-scaling} gives $6.5\times10^{-4}$.
The final learning rate stays at $5$\% of the peak, $3.25\times10^{-5}$.
The rule only involves the width.
The depth, the number of parameters and the batch size do not enter it.

\begin{table}[H]
    \centering
    \caption{\textbf{Model sizes.} Hyperparameters that change with model size.
    Other settings are shared (Table~\ref{tab:pretrain-hparams}).
    The dimension of the embeddings coincides with the encoder width.
    The decoder is a single cross-attention layer and holds about $2$\% of the parameters at every size.}
    \label{tab:model-sizes}
    \begin{tabular}{lrrrr}
    \toprule
    \textbf{Size} & \textbf{7.2M} & \textbf{14.5M} & \textbf{54.3M} & \textbf{111.6M} \\
    \midrule
    \multicolumn{5}{l}{\textbf{\emph{Encoder}}} \\
    \textbf{Size} & $7.0$M & $14.2$M & $53.1$M & $109.2$M \\
    \textbf{Width} & $256$ & $320$ & $512$ & $640$ \\
    \textbf{Depth} & $6$ & $8$ & $12$ & $16$ \\
    \textbf{\# Heads} & $8$ & $5$ & $8$ & $10$ \\
    \textbf{Head dim.} & $32$ & $64$ & $64$ & $64$ \\
    \midrule
    \multicolumn{5}{l}{\textbf{\emph{Decoder}}} \\
    \begin{tabular}[c]{@{}l@{}}\textbf{Size}\\\textbf{(\% total)}\end{tabular}
        & \begin{tabular}[c]{@{}r@{}}$0.14$M\\($2.0$\%)\end{tabular}
        & \begin{tabular}[c]{@{}r@{}}$0.30$M\\($2.1$\%)\end{tabular}
        & \begin{tabular}[c]{@{}r@{}}$1.13$M\\($2.1$\%)\end{tabular}
        & \begin{tabular}[c]{@{}r@{}}$2.45$M\\($2.2$\%)\end{tabular} \\
    \textbf{Width} & $48$ & $72$ & $144$ & $216$ \\
    \textbf{\# Heads} & $2$ & $3$ & $6$ & $9$ \\
    \textbf{Head dim.} & $24$ & $24$ & $24$ & $24$ \\
    \midrule
    \multicolumn{5}{l}{\textbf{\emph{Learning rate}}} \\
    \textbf{Peak} & $8\times10^{-4}$ & $8\times10^{-4}$ & $8\times10^{-4}$ & $6.5\times10^{-4}$ \\
    \textbf{Final} & $4\times10^{-5}$ & $4\times10^{-5}$ & $4\times10^{-5}$ & $3.25\times10^{-5}$ \\
    \midrule
    \textbf{Train EEGh} & $5$k & $5$k & $21$k & $36$k \\
    \textbf{Train patches} & $235$M & $235$M & $600$M & $1.48$B \\
    \bottomrule
\end{tabular}

\end{table}

\begin{table}[H]
  \centering
  \caption{\textbf{Pretraining hyperparameters.} Ranges span the four model sizes.
  Single values are shared by all of them.}
  \label{tab:pretrain-hparams}
  \begin{tabular}{ll}
      \toprule
      \textbf{Hyperparameter} & \textbf{Value} \\
      \midrule
      \multicolumn{2}{l}{\textbf{\emph{Input}}} \\
      \textbf{Sampling rate}                              & $128$\,Hz \\
      \textbf{Segment length}                             & $30$\,s \\
      \textbf{Patch length}                               & $1$\,s ($128$ samples) \\
      \textbf{Amplitude standardization}                  & none \\
      \textbf{Masking}                                    & random patches, ratio $0.7$ \\
      \midrule
      \multicolumn{2}{l}{\textbf{\emph{Encoder}}} \\
      \textbf{MLP ratio}                                  & $4$ \\
      \textbf{Patch embedding}                            & linear \\
      \textbf{Positional encoding}                        & learnable 4D Fourier features \\
      \quad \textbf{Fourier frequency init.\ std}         & $3.0$ \\
      \quad \textbf{Electrode-coordinate noise}           & $30$\,dB SNR (train) \\
      \textbf{Dropout}                                    & $0.1$ \\
      \midrule
      \multicolumn{2}{l}{\textbf{\emph{Decoder}}} \\
      \textbf{Depth}                                      & $1$ \\
      \textbf{Cross-attention dropout}                    & $0.2$ \\
      \midrule
      \multicolumn{2}{l}{\textbf{\emph{Objective}}} \\
      \textbf{Latent dimension}                           & encoder width \\
      \textbf{Sample-entropy weight ($\mu_s$)}            & $10^{-4}$ -- $1$ \\
      \textbf{Batch-entropy weight ($\mu_b$)}             & $1$ \\
      \textbf{RankMeCov weight ($\mu_{rc}$)}              & $10^{-4}$ -- $1$ \\
      \midrule
      \multicolumn{2}{l}{\textbf{\emph{Optimization}}} \\
      \textbf{Optimizer}                                  & AdamW, $\beta = (0.9, 0.95)$ \\
      \textbf{Weight decay}                               & $0.05$ \\
      \textbf{Epochs}                                     & $20$ \\
      \textbf{Effective batch size}                       & $1024$ \\
      \textbf{Gradient clipping (norm)}                   & $0.5$ \\
      \textbf{Precision}                                  & bfloat16 mixed \\
      \midrule
      \multicolumn{2}{l}{\textbf{\emph{Learning rate}}} \\
      \textbf{Peak, final}                                & per size (Table~\ref{tab:model-sizes}) \\
      \textbf{Schedule}                                   & $50$\% linear $0.5\times\to1\times$ peak \\
                                                          & $50$\% cosine decay \\
      \midrule
      \multicolumn{2}{l}{\textbf{\emph{Data}}} \\
      \textbf{Training segments}                          & $0.60$\,M -- $4.32$\,M \\
      \textbf{Validation set}                             & $312$\,h ($37\,486$ segments) \\
      \bottomrule
  \end{tabular}
\end{table}

\begin{table}[H]
    \centering
    \caption{\textbf{Pretraining databases.} Recording hours (EEG h) and patches of each source database in each pretraining dataset, grouped by data category.}
    \label{tab:pretraining-databases}
    \begin{tabular}{lrrrrrrrr}
    \toprule
     & \multicolumn{2}{c}{5k h (train)} & \multicolumn{2}{c}{21k h (train)} & \multicolumn{2}{c}{36k h (train)} & \multicolumn{2}{c}{300 h (val/test)} \\
    \cmidrule(lr){2-3} \cmidrule(lr){4-5} \cmidrule(lr){6-7} \cmidrule(lr){8-9}
    Database & EEG h & Tokens & EEG h & Tokens & EEG h & Tokens & EEG h & Tokens \\
    \midrule
    \emph{Proprietary EEG (2)} & \multicolumn{2}{c}{\emph{$36.9\,\%$ of hours}} & \multicolumn{2}{c}{\emph{$16.8\,\%$ of hours}} & \multicolumn{2}{c}{\emph{$38.3\,\%$ of hours}} & \multicolumn{2}{c}{\emph{$33.8\,\%$ of hours}} \\
    EEG-Ambulatory-US & $563$ & $43$M & $1\,382$ & $104$M & $7\,834$ & $592$M & $17.1$ & $1.3$M \\
    EEG-Routine-FR & $1\,288$ & $96$M & $2\,132$ & $159$M & $5\,971$ & $439$M & $88.5$ & $6.6$M \\
    \midrule
    \emph{Proprietary sleep (2)} & \multicolumn{2}{c}{\emph{$37.4\,\%$ of hours}} & \multicolumn{2}{c}{\emph{$52.8\,\%$ of hours}} & \multicolumn{2}{c}{\emph{$45.2\,\%$ of hours}} & \multicolumn{2}{c}{\emph{$30.4\,\%$ of hours}} \\
    PSG-SleepLab-US & $1\,152$ & $25$M & $7\,802$ & $168$M & $11\,566$ & $250$M & $42.7$ & $0.9$M \\
    PSG-SleepLab-FR & $722$ & $17$M & $3\,231$ & $71$M & $4\,707$ & $103$M & $52.3$ & $1.2$M \\
    \midrule
    \emph{Public EEG (9)} & \multicolumn{2}{c}{\emph{$10.6\,\%$ of hours}} & \multicolumn{2}{c}{\emph{$2.5\,\%$ of hours}} & \multicolumn{2}{c}{\emph{$1.5\,\%$ of hours}} & \multicolumn{2}{c}{\emph{$19.4\,\%$ of hours}} \\
    tuhAbnormal-v2-train & $208$ & $16$M & $208$ & $16$M & $208$ & $16$M & $37.9$ & $2.9$M \\
    tuhEpilepsy-v1 & $102$ & $7.8$M & $102$ & $7.8$M & $102$ & $7.8$M & $4.4$ & $0.3$M \\
    tuhSeizure-v2 & $89.3$ & $7.0$M & $89.3$ & $7.0$M & $89.3$ & $7.0$M & $8.4$ & $0.7$M \\
    tuhAbnormal-v2-test & $40.2$ & $3.0$M & $40.2$ & $3.0$M & $40.2$ & $3.0$M & $3.2$ & $0.2$M \\
    tuhEvents-v101-train & $35.5$ & $2.7$M & $35.5$ & $2.7$M & $35.5$ & $2.7$M & $3.5$ & $0.3$M \\
    tuhSeizure-v2-train & $15.4$ & $1.2$M & $15.4$ & $1.2$M & $15.4$ & $1.2$M & $0.7$ & $49$k \\
    uarizona\_depression\_rest\_eeg & $15.5$ & $3.3$M & $15.5$ & $3.3$M & $15.5$ & $3.3$M & -- & -- \\
    tuhEvents-v101-test & $13.7$ & $1.0$M & $13.7$ & $1.0$M & $13.7$ & $1.0$M & $2.5$ & $0.2$M \\
    tuhArtifact & $9.8$ & $0.7$M & $9.8$ & $0.7$M & $9.8$ & $0.7$M & -- & -- \\
    \midrule
    \emph{Public sleep (2)} & \multicolumn{2}{c}{\emph{$15.1\,\%$ of hours}} & \multicolumn{2}{c}{\emph{$27.9\,\%$ of hours}} & \multicolumn{2}{c}{\emph{$15.0\,\%$ of hours}} & \multicolumn{2}{c}{\emph{$16.4\,\%$ of hours}} \\
    shhs & $375$ & $2.7$M & $4\,960$ & $36$M & $4\,542$ & $33$M & $25.6$ & $0.2$M \\
    homepap & $382$ & $8.6$M & $870$ & $20$M & $870$ & $20$M & $25.6$ & $0.6$M \\
    \bottomrule
\end{tabular}

\end{table}

\subsubsection{Compute}\label{app:compute}
All backbones are pretrained with PyTorch DDP on the Jean Zay supercomputer (IDRIS), on nodes of $4$ GPUs (Table~\ref{tab:compute}).
Training uses bf16 mixed precision on NVIDIA H100 GPUs.
It uses fp32 on NVIDIA V100 GPUs, which have no native bf16 support.

\begin{table}[H]
    \centering
    \caption{\textbf{Pretraining compute.} Hardware and cost of one pretraining run per model size.
    bf16 m.: bf16 mixed precision.
    Hours: wall-clock time; GPU-h: GPU-hours.
    Ranges span the backbones of each size.
    Seeds: pretraining seeds of the regularization grid of each size.
    Dec./enc.: decoder parameters as a share of the encoder parameters.}
    \label{tab:compute}
    \setlength{\tabcolsep}{2.5pt}
    \begin{tabular}{lllrrrr}
    \toprule
    \textbf{Size} & \textbf{GPUs} & \textbf{Precision} & \textbf{Hours} & \textbf{GPU-h} & \textbf{Seeds} & \textbf{Dec./enc.} \\
    \midrule
    $7.1$M & $8$ V100 & fp32 & $1.7$--$1.8$ & $14$--$15$ & $3$ & $2.1$\% \\
    $14.2$M & $8$ V100 & fp32 & $2.2$--$2.3$ & $17$--$18$ & $3$ & $2.1$\% \\
    $53.1$M & $4$ H100 & bf16 m. & $3.7$--$3.8$ & $15$ & $1$ & $2.1$\% \\
    $109.2$M & $8$ H100 & bf16 m. & $6.7$--$6.8$ & $54$ & $1$ & $2.2$\% \\
    \bottomrule
\end{tabular}

\end{table}

\subsubsection{Compute cost of the latent regularizers}\label{app:loss-cost}
\begin{figure}[H]
    \centering
    \begin{subfigure}{0.49\textwidth}
        \centering
        \includegraphics{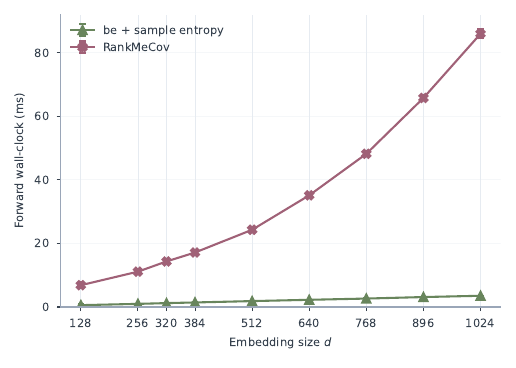}
        \caption{Compute of the latent regularizers}
        \label{fig:loss-time}
    \end{subfigure}
    \hfill
    \begin{subfigure}{0.49\textwidth}
        \centering
        \includegraphics{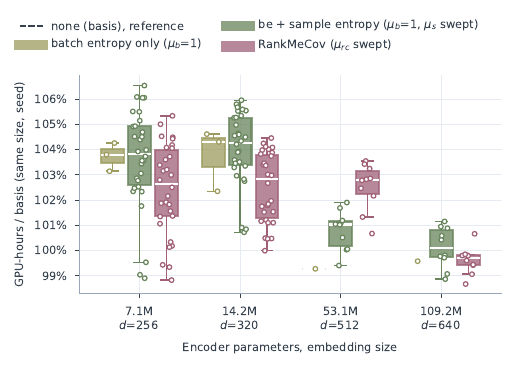}
        \caption{Pretraining cost}
        \label{fig:gpuh_vs_size}
    \end{subfigure}
    \caption{\textbf{Cost of the latent regularizers.} (a) Wall-clock of one forward computation of each regularizer on $8{,}192$ embeddings, on a laptop RTX 3050 Ti GPU.
    Markers: median; error bars: quartiles over $10$ trials of $20$ runs.
    (b) GPU-hours of each regularized run divided by those of the basis run of the same size and seed, pooled over the regularizer weights and seeds.
    Boxes: quartiles and median; dots: runs.}
    \label{fig:loss-cost}
\end{figure}

The latent regularizers act on the $B$ patch embeddings encoded on one GPU, each of size $d$.
The sample and batch entropies need one softmax and one entropy per embedding.
Their cost is therefore $\mathcal{O}(Bd)$.
RankMeCov needs the $d\times d$ covariance matrix of the embeddings and its eigendecomposition.
Its cost is therefore $\mathcal{O}(Bd^2 + d^3)$.
Measured in isolation, RankMeCov is $11$ to $24$ times slower than the entropies (Fig.~\ref{fig:loss-time}).
The measured overhead of pretraining does not follow this ordering (Fig.~\ref{fig:gpuh_vs_size}).
At $7.1$M and $14.2$M, it is $3$--$4$\% for both regularizers.
It is also larger for the entropies than for RankMeCov.
The theoretical advantage of the entropy regularizers is therefore not visible in the pretraining cost, whose overhead does not scale with the number of operations.

\subsection{Other measures of dimensional collapse}\label{app:ranks}
\begin{figure}[H]
    \centering
    \includegraphics{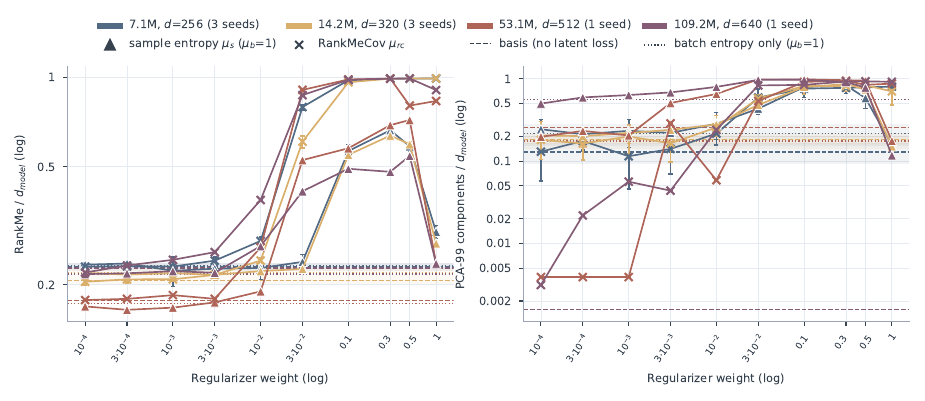}
    \caption{\textbf{Other measures of dimensional collapse.} RankMe (left) and PCA-99 (right, Eq.~\eqref{eq:pca99}) of the embeddings, as a fraction of $d$, on the validation set at the best epoch, versus the regularizer weight.
    Markers, lines and seeds as in Fig.~\ref{fig:size_comparison}.}
    \label{fig:size_comparison_ranks}
\end{figure}

Besides RankMeCov (Eq.~\eqref{eq:rankme-cov}), two other measures of dimensional collapse are reported.
Both are computed from the singular values $\sigma_1\geq\dots\geq\sigma_d$ of the same mean-centered embeddings as RankMeCov: all the patch embeddings of the first $10$ validation batches of one GPU, at the end of each epoch, with a randomized SVD.
RankMe~\citeapp{garridoRankMeAssessingDownstream2023} is
\begin{equation}\label{eq:rankme}
    \mathrm{RankMe}(\mathbf{E}) = \exp\Big(-\sum_{k=1}^d q_k\log q_k\Big),\quad q_k = \frac{\sigma_k}{\sum_{l=1}^d\sigma_l},
\end{equation}
where $q_k$ is the share of the $k$-th singular value in their sum.
It differs from RankMeCov only by the use of the singular values instead of their squares, the variances.
Directions of little variance thus count more in RankMe.
PCA-99 is
\begin{equation}\label{eq:pca99}
    \mathrm{PCA}\text{-}99(\mathbf{E}) = \min\Big\{m : \sum_{k=1}^m p_k \geq 0.99\Big\},
\end{equation}
where $p_k$ is the share of the total variance along the $k$-th principal direction (Eq.~\eqref{eq:rankme-cov}): the number of principal components that explain $99$\% of the variance.
Unlike the two effective ranks, PCA-99 ignores how the variance is spread among its $m$ components.
It also ignores the directions that together hold the last $1$\% of the variance.
Both measures are divided by $d$ in Fig.~\ref{fig:size_comparison_ranks}, so that the backbones of different sizes share a ceiling of $1$.

\subsection{Downstream probing protocol}\label{app:probing-protocol}
The protocol is the same for every backbone and every task, without per-task tuning.
The only per-task settings are the batch size and the gradient accumulation (Table~\ref{tab:ft-hparams}).

\begin{table}[H]
  \centering
  \caption{\textbf{Probing hyperparameters.} Ranges span the task configurations.
  Single values are shared by all tasks.}
  \label{tab:ft-hparams}
  \begin{tabular}{ll}
    \toprule
    \textbf{Hyperparameter} & \textbf{Value} \\
    \midrule
    \multicolumn{2}{l}{\textbf{\emph{Data}}} \\
    \textbf{Maximum record length}                     & $3$\,h \\
    \textbf{Maximum training data}                     & $500$\,h per task \\
    \midrule
    \multicolumn{2}{l}{\textbf{\emph{Model}}} \\
    \textbf{Backbone}                                  & frozen \\
    \textbf{Head}                                      & MQA \\
    \quad \textbf{Queries $K$}                         & $4$ \\
    \quad \textbf{Bottleneck dimension $d_b$}          & $64$ \\
    \quad \textbf{Dropout}                             & $0.1$ \\
    \textbf{Event window $L$ (event tasks)}            & $30$ patches ($30$\,s) \\
    \midrule
    \multicolumn{2}{l}{\textbf{\emph{Optimization}}} \\
    \textbf{Optimizer}                                 & AdamW \\
    \textbf{Learning rate}                             & $10^{-4}$ \\
    \textbf{Weight decay}                              & $10^{-2}$ \\
    \textbf{Schedule}                                  & constant, no warm-up \\
    \textbf{Maximum epochs}                            & $50$ \\
    \textbf{Early stopping}                            & val. loss, patience $5$ epochs \\
    \textbf{Model selection}                           & lowest val. loss \\
    \textbf{Validation frequency}                      & every epoch \\
    \textbf{Batch size (recordings)}                   & $2$ -- $64$ \\
    \textbf{Gradient accumulation}                     & $1$ -- $8$ steps \\
    \textbf{Effective batch (recordings)}              & $4$ -- $512$ \\
    \textbf{Gradient clipping}                         & none \\
    \textbf{Loss}                                      & cross-entropy, unweighted \\
    \textbf{Precision}                                 & mixed (train), float32 (test) \\
    \bottomrule
\end{tabular}
\end{table}

\paragraph{Preprocessing}
Downstream recordings go through the same preprocessing as the pretraining data (Section~\ref{sec:pretrain-data}).
Channels are mapped to the 10--05 system, and gaps in the signal are filled with the nearest valid sample.
Line noise is removed at the original sampling rate with a second-order IIR notch filter of width $1$\,Hz, at $50$ or $60$\,Hz depending on the country of acquisition.
Signals are resampled to $128$\,Hz, with a second-order Butterworth anti-aliasing low-pass filter at the new Nyquist frequency followed by linear interpolation.
A fifth-order Butterworth high-pass filter at $0.5$\,Hz removes slow drifts, and the channels are re-referenced to their common average.
All filters are applied forward and backward, so they introduce no phase shift.
To bound the cost of the evaluation, every record is truncated to its first $3$\,h when read.

\paragraph{Splits}
Every task has a held-out test set, defined when the task is built.
It is the same for all backbones and seeds, and is never used for model selection.
The validation set is drawn from the remaining recordings, so that it holds $15$\% of the hours used for training and validation.
Training is limited to $500$\,h per task, which only binds on the largest tasks.
Hours are counted after truncation, so the limit describes what the head actually sees.
The draw of the training and validation recordings depends on the probing seed.

\paragraph{From a recording to a grid of patch embeddings}
The unit of a downstream sample is a complete recording, while the context of the backbone is $30$\,s.
A recording $X \in \mathbb{R}^{C\times T}$ is zero-padded to $S$ consecutive segments of duration $D_{\mathrm{seg}} = 30$\,s, encoded independently,
\begin{equation}
  S = \left\lceil \frac{T}{f_s\,D_{\mathrm{seg}}} \right\rceil,
\end{equation}
where $C$ is the number of channels, $T$ the number of samples and $f_s$ the sampling rate.
The encoded segments are concatenated along time into one grid $Z \in \mathbb{R}^{C\times P\times d}$ per recording, with a validity mask $M \in \{0,1\}^{C\times P}$, where $P$ is the number of patches of the recording.
Padding from segmentation, from batching recordings of different lengths, or from different channel counts is marked invalid in $M$.
It is excluded from the attention and from the mean of the probing head, so predictions do not depend on batching.

\paragraph{Record and event scoring}
Record tasks reduce all valid patch embeddings of a recording to one prediction.
Event tasks (Helsinki seizure and HMC sleep) split the grid into non-overlapping windows of $L = 30$ patches, that is $30$\,s, and apply the same head to each window.
The trailing partial window is zero-padded, and the labels are built with the same windows, so predictions and targets match window for window.
A window is labeled with the event it overlaps, and with the background class otherwise.

\paragraph{Probing head}
Let $\mbE \in \mathbb{R}^{N\times d}$ be the valid patch embeddings $\mbe_1,\dots,\mbe_N$ of a recording, or of a window, flattened over channels and time.
The MQA head predicts the $q$ class logits
\begin{equation}
  g_{\varphi}(\mbE) = W_c\,\mbh + b_c\in\R^q,
\end{equation}
where $W_c\in\R^{q\times d}$ and $b_c\in\R^{q}$ are the weights and bias of the output layer, and $\mbh \in \mathbb{R}^{d}$ is the pooled embedding
\begin{equation}
  \mbh = W_o\,\mathrm{vec}\!\left(A\,\mbE W_v\right) + b_o + \frac{1}{N}\sum_{n=1}^{N} \mbe_n.
\end{equation}
Here, $W_v \in \mathbb{R}^{d\times d_b}$ projects the patch embeddings to a bottleneck space of dimension $d_b \ll d$, $W_o \in \mathbb{R}^{d\times K d_b}$ and $b_o$ map the $K$ pooled vectors back to dimension $d$, and the last term is the mean of the patch embeddings.
$A$ is the attention of the $K$ learnable queries $Q \in \mathbb{R}^{K\times d_b}$ over the patch embeddings,
\begin{equation}
  A = \mathrm{softmax}\!\left(\frac{Q\,(\mbE W_k)^{\top}}{\sqrt{d_b}}\right) \in \mathbb{R}^{K\times N},
\end{equation}
where $W_k \in \mathbb{R}^{d\times d_b}$ is the key projection.
The queries share one key and one value projection, as in multi-query attention (Section~\ref{sec:finetuning-strategy}).
The equations omit the layer normalizations and dropout of the head, and the mask that restricts the softmax and the mean to valid patch embeddings.
Setting $W_o = 0$ and $b_o = 0$ gives $\mbh = \frac{1}{N}\sum_{n} \mbe_n$, so the head contains the mean-pooled linear probe, and the residual mean makes that solution available from initialization.
The classifier stays linear in the embedding space of the backbone.
With $K=4$, $d_b=64$ and no feed-forward block, the head holds $\mathcal{O}(K d_b d)$ parameters.

\paragraph{Optimization}
Only the head is trained.
The backbone runs in evaluation mode, without dropout and without gradients.
Its embeddings do not change during training.
They are therefore computed once for each split before the head is trained, and stored in half precision.
The head is trained with AdamW, with $\beta_1 = 0.9$, $\beta_2 = 0.999$ and a weight decay of $10^{-2}$.
The learning rate is constant at $10^{-4}$, without warm-up or decay.
Gradients are not clipped.
A batch holds $2$ to $64$ recordings, and gradients are accumulated over $1$ to $8$ batches.
The effective batch is thus $4$ to $512$ recordings.
The training recordings are shuffled at every epoch.
Training uses 16-bit mixed precision, and testing uses float32.

\paragraph{Loss, early stopping and model selection}
Heads are trained with the cross-entropy loss, without class weights.
For event tasks, the loss is averaged over the valid windows, so recordings are weighted by their number of windows and the validation loss does not depend on batching.
The validation loss is computed at the end of every epoch.
Training stops when the validation loss has not decreased for $5$ consecutive epochs, and after at most $50$ epochs.
The checkpoint with the lowest validation loss is restored before testing.
Early stopping and model selection monitor the loss, so one criterion serves binary, multiclass, record and event tasks alike.
The test set plays no part in either.

\paragraph{Metrics and seeds}
Every task reports the AUROC, the AUPRC and the $F_1$ score on its test set.
Multiclass tasks use the macro average over classes, one-versus-rest for the AUROC and the AUPRC.
Event tasks are scored per window, pooling the windows of all test recordings.
Each pair of task and backbone is probed with $5$ seeds.
The seeds set the initialization of the head, the order of the training samples and the draw of the training and validation recordings, while the test set is fixed.
We report the mean and standard deviation over seeds.

\subsection{Downstream tasks}\label{app:tasks}
The public tasks are evaluated across subjects.
The proprietary tasks are evaluated across hospitals.
Records, hours, record lengths and channel counts are given in Table~\ref{tab:downstream-tasks}.

\paragraph{TUAB}
The task uses the Temple University Hospital Abnormal EEG Corpus, a subset of the TUH EEG Corpus~\citeapp{obeidTempleUniversityHospital2016} and the largest public labeled dataset for normal versus abnormal EEG classification.
Each recording is a routine clinical EEG, labeled at the study level by a neurologist as normal or abnormal.
The abnormal class covers a broad range of pathologies, such as epilepsy, encephalopathy and focal slowing.
The task is binary and scored per recording.
It is the standard benchmark for this problem in the literature.

\paragraph{TUEP}
The task uses the TUH EEG Epilepsy Corpus (v3.0.0)~\citeapp{velosoBigDataResources2017}, a public subset of the TUH EEG Corpus, balanced between $100$ patients with epilepsy and $100$ without.
Patients were labeled by searching their clinical EEG reports for diagnosis, medication history and EEG features such as spikes and sharp waves.
The labels were verified by a board-certified neurologist.
Each patient has several sessions.
The task is binary classification of each recording as epileptic or non-epileptic.

\paragraph{HMS}
The task uses the public 2024 Kaggle dataset of Harvard Medical School and the Critical Care EEG Monitoring Research Consortium~\citeapp{jingDevelopmentExpertLevelClassification2023}, recorded from critically ill patients with a standard 19-electrode 10-20 montage.
Its $50$\,s EEG segments are annotated by several independent experts into six patterns of harmful brain activity: seizure, lateralized and generalized periodic discharges, lateralized and generalized rhythmic delta activity, and other.
The experts' votes form a soft label, which is converted to a hard label for this task.
Training and test sets are split by patient.

\paragraph{Helsinki seizure}
The task uses the public Helsinki neonatal EEG dataset~\citeapp{stevensonDatasetNeonatalEEG2019}: term neonates (post-menstrual age $35$--$45$ weeks) admitted to the neonatal intensive care unit of Helsinki University Hospital for suspected seizures.
Recordings last about one hour.
Seizures were annotated independently by three expert neurophysiologists.
By consensus, $39$ neonates had seizures and $22$ were seizure-free.
The task is seizure detection along the recording, on $30$\,s windows labeled positive when any of the three annotators marked a seizure in it.
Neonatal EEG differs strongly from adult EEG (discontinuous activity, burst suppression, immature waveforms).
The task thus tests generalization across developmental stages.

\paragraph{BCI IV-2a}
The task uses the BCI Competition IV dataset 2a~\citeapp{tangermannReviewBCICompetition2012} (Graz University of Technology, 2008), in which nine healthy subjects performed cued motor imagery of the left hand, right hand, both feet and tongue.
EEG was recorded with $22$ electrodes at $250$\,Hz, in two sessions on different days of $288$ trials each, with $4$\,s of imagery after a visual cue.
The task is four-class classification of each trial, tested on subjects held out from training.
It probes event-related desynchronization and synchronization over the sensorimotor cortex, patterns that differ from those of clinical EEG.

\paragraph{Dementia}
The task uses resting-state, eyes-closed routine EEG from the OpenNeuro dataset ds004504~\citeapp{miltiadousDatasetScalpEEG2023} (AHEPA University Hospital, Thessaloniki), recorded with a 19-electrode 10-20 montage at $500$\,Hz.
The population comprises $29$ healthy controls, $36$ patients with Alzheimer's disease and $23$ with frontotemporal dementia.
The task is three-class classification of each recording.
Telling Alzheimer's disease from frontotemporal dementia is clinically difficult, as both share EEG patterns.

\paragraph{PD survival}
The task uses $2$-minute resting-state EEG of $94$ patients with Parkinson's disease, recorded on medication.
It is binary classification of the three-year mortality status: $22$ patients died within three years of the recording, $72$ did not.
The dataset was first used by the LEAPD algorithm (University of Iowa)~\citeapp{jamshidiLinearPredictiveCoding2025} to show that a short resting EEG can predict mortality in Parkinson's disease.
The task is a difficult prognostic one, given the heterogeneity of the disease and the class imbalance.

\paragraph{HMC sleep}
The task uses whole-night polysomnographies recorded in 2018 at the sleep center of the Haaglanden Medisch Centrum (The Hague), public on PhysioNet~\citeapp{alvarez-estevezInterdatabaseValidationDeep2021}.
The cohort is heterogeneous.
It includes patients referred for a range of sleep disorders, without further selection ($85$ men, $63$ women, mean age $53.9 \pm 15.4$ years), recorded in hospital or ambulatory.
Each recording has four EEG derivations (F4/M1, C4/M1, O2/M1, C3/M2).
Sleep was scored by trained technicians following the AASM guidelines.
The task is five-class sleep staging (W, N1, N2, N3, REM) along the night.

\paragraph{Alcohol withdrawal}
The task uses proprietary routine EEG recordings of adults from EEG-Routine-FR.
Each recording is classified as active alcohol withdrawal, delirium tremens (the severe and rarer complication of withdrawal) or a normal EEG.
The labels come from the clinical context written by the prescriber, not from EEG findings.
The normal class is built from EEGs requested in a comparable clinical context (seizure, confusion, impaired vigilance or intensive care) without any alcohol-related mention.

\paragraph{Down syndrome}
The task uses proprietary routine EEG recordings of adults ($18$ years or older) from EEG-Routine-FR.
The positive class comprises patients with a documented trisomy~21 diagnosis.
The negative class comprises adults with no documented trisomy~21, matched on age.
The task is binary classification of each recording.

\paragraph{Coma}
The task uses proprietary routine scalp EEG recordings of adults from EEG-Routine-FR.
It predicts whether the patient was in a coma at the time of recording.
The positive class covers coma of any documented depth (Glasgow coma scale $3$--$4$ or $5$--$8$, or coma documented without a score), with the label taken from the clinical summary rather than from the EEG report.
The negative class comprises adults recorded in the same hospital setting, with no documented coma and no epileptic or encephalopathic abnormality in the EEG conclusion.
They are not healthy.
They were assessed for a suspected seizure or a transient event, or had altered vigilance without coma, or a history of epilepsy or stroke.
A minority were ventilated, intubated or sedated.

\paragraph{Benzodiazepine use}
The task uses the EEG channels of proprietary full-night polysomnographies recorded in sleep laboratories (PSG-SleepLab-US).
The label is benzodiazepine use, as declared by the patient in the sleep questionnaire.
Benzodiazepines act on sleep architecture.
The task thus tests whether this exposure can be read from the sleep EEG alone.

\paragraph{Chronic kidney disease}
The task uses the EEG channels of proprietary baseline full-night polysomnographies of adults (PSG-SleepLab-US).
The label is the presence of a kidney disease reported by the patient in a questionnaire, not established by a clinical examination of the kidney.
The task tests whether a systemic, non-neurological disease leaves a detectable imprint on the sleep EEG.

\subsection{NeuralBench evaluation details}\label{app:neuralbench}
We use the NeuralBench library~\citeapp{banvilleNeuralBenchUnifyingFramework2026} (version $0.2.2$) with the protocol of its public leaderboard.
BioSerenity-$\mathcal{H}$1 is loaded as an external model.
The scores of baseline models are downloaded from the NeuralBench leaderboard where the same protocol applied. 

\paragraph{Tasks}
Table~\ref{tab:neuralbench-tasks} lists the $20$ tasks.
Their datasets are referenced in~\citeapp{banvilleNeuralBenchUnifyingFramework2026}.
Each task has a single fixed split, drawn once with a fixed random state.
The three seeds thus share the same split.
Seventeen tasks split the subjects at random into train, validation and test sets ($60$/$20$/$20$\%).
The mental imagery task uses the second session of every subject as test set.
Its validation set is $10$\% of the windows of the first session.
The clinical event and pathology tasks use the official evaluation sets of the TUH EEG Events and Abnormal corpora as test sets.
Their validation sets are $20$\% of the training subjects.
Each pathology recording is cropped to the $20$ minutes after its first $60$\,s.
Each sleep recording keeps at most $30$ minutes of wake before and after sleep.
The examples are windows cut from the recordings.
The scores are computed per window.
Clinical events is a multilabel task over six labels (spike and sharp wave, generalized and lateralized periodic discharges, eye movement, artifact, background).
Artifacts is a multilabel task over five labels (eye movement, chewing, shivering, muscle, electrode).
Both are scored by the macro F1 score.
The other tasks are scored by the balanced accuracy.

\begin{table}[H]
  \centering
  \caption{\textbf{NeuralBench tasks.} Subjects in the train, validation and test sets, number of classes and window length.}
  \label{tab:neuralbench-tasks}
  \begin{tabular}{lllrrr}
    \toprule
    Task & Dataset & Population & Subjects & Classes & Window \\
    \midrule
    Clinical events & TUH EEG Events v2.0.1 & hospital patients & $232$/$58$/$80$ & $6$ (multilabel) & $3$\,s \\
    Dementia & OpenNeuro ds004504 & Alzheimer's, frontotemporal dementia, controls & $52$/$18$/$18$ & $3$ & $5$\,s \\
    Depression & Mumtaz 2018 & major depressive disorder, controls & $38$/$13$/$13$ & $2$ & $5$\,s \\
    Parkinson's & Singh 2021 & Parkinson's disease, controls & $77$/$26$/$26$ & $2$ & $5$\,s \\
    Pathology & TUH Abnormal v3.0.1 & hospital patients, normal vs abnormal & $1660$/$416$/$253$ & $2$ & $5$\,s \\
    Schizophrenia & Albrecht 2019 & schizophrenia, controls & $45$/$16$/$16$ & $2$ & $5$\,s \\
    Seizure & CHB-MIT & children and adolescents with epilepsy & $13$/$5$/$5$ & $2$ & $5$\,s \\
    Artifact & TUH Artifact v3.0.1 & hospital patients & $127$/$43$/$43$ & $5$ (multilabel) & $3$\,s \\
    Motor execution & Srisrisawang 2024 & healthy adults, reaching movements & $12$/$4$/$4$ & $16$ & $3$\,s \\
    ERN & ERP CORE & healthy young adults, correct vs error responses & $24$/$8$/$8$ & $2$ & $1$\,s \\
    LRP & ERP CORE & healthy young adults, left vs right hand responses & $24$/$8$/$8$ & $2$ & $1$\,s \\
    MMN & ERP CORE & healthy young adults, deviant vs standard tones & $24$/$8$/$8$ & $2$ & $1$\,s \\
    N170 & ERP CORE & healthy young adults, faces vs cars & $24$/$8$/$8$ & $2$ & $1$\,s \\
    N2pc & ERP CORE & healthy young adults, target in left vs right hemifield & $24$/$8$/$8$ & $2$ & $1$\,s \\
    N400 & ERP CORE & healthy young adults, related vs unrelated word pairs & $24$/$8$/$8$ & $2$ & $1$\,s \\
    Mental imagery & Scherer 2015 & end-users with disability, five mental tasks & $9$/$9$/$9$ (by session) & $5$ & $4$\,s \\
    P300 & BNCI 2015-009 & healthy adults, auditory target vs non-target & $12$/$4$/$5$ & $2$ & $1$\,s \\
    SSVEP & Wang 2017 & healthy adults, $40$-target speller & $20$/$7$/$7$ & $40$ & $4$\,s \\
    c-VEP & Thielen 2021 & healthy adults, $20$-target speller & $18$/$6$/$6$ & $20$ & $4$\,s \\
    Sleep stage & Sleep-EDF Expanded & healthy adults and elderly, W, N1, N2, N3, REM & $46$/$16$/$16$ & $5$ & $30$\,s \\
    \bottomrule
  \end{tabular}
\end{table}

\paragraph{Training}
All the weights of BioSerenity-$\mathcal{H}$1 are fine-tuned, with a linear head on the average of its output patch embeddings over the channels and time.
Training uses the NeuralBench defaults: AdamW with a learning rate of $10^{-4}$ and a weight decay of $0.05$, a one-cycle schedule with $10$\% of warm-up and a cosine decay, applied per step, batches of $64$ windows, gradients clipped to a norm of $1$, and fp32 precision.
Training lasts at most $40$ epochs, with early stopping after $5$ epochs without improvement of the validation score (macro F1 for clinical events, balanced accuracy otherwise).
Mental imagery uses its own task settings: a learning rate of $5 \times 10^{-4}$, at most $100$ epochs and a patience of $15$ epochs.
The seeds $33$, $34$ and $35$ change the initialization and the data order only.

\paragraph{Preprocessing}
Each model has its own preprocessing in NeuralBench.
For BioSerenity-$\mathcal{H}$1 we reproduce that of pretraining (Section~\ref{sec:pretrain-data}): notch filters at $50$ and $60$\,Hz, resampling to $128$\,Hz, a $0.5$\,Hz high-pass filter and signals in $\mu$V, without standardization.
The common average reference is applied inside the model.
The channels named T3, T4, T5 and T6 are renamed T7, T8, P7 and P8, the names of the electrode positions of BioSerenity-$\mathcal{H}$1.
For BioSerenity-E1 we reproduce its own pretraining preprocessing, with a $0.5$--$45$\,Hz band-pass filter instead of the high-pass filter.
It takes only $16$\,s windows of its $16$ channels of the 10--20 system.
Its missing channels and the time beyond the task window are filled with its pretrained mask token.
Only the real patches are pooled.
NeuralBench then clips every input at $\pm 20$, its default for standardized signals.
For both BioSerenity models, whose inputs are in $\mu$V, this clips the signal at $\pm 20\,\mu$V, below the amplitude of much of the EEG.
The reported scores include this clipping.

\paragraph{Overlap with the pretraining data}
The pretraining dataset of BioSerenity-$\mathcal{H}$1 ($36$k hours, Table~\ref{tab:pretraining-databases}) contains, without their labels, recordings of the TUH EEG Events (v1.0.1) and TUH Abnormal (v2) corpora.
These include the evaluation sets of both corpora, which are the test sets of the clinical event and pathology tasks in NeuralBench, in later versions (v2.0.1 and v3.0.1).
Without these two tasks, BioSerenity-$\mathcal{H}$1 keeps the best overall average rank.
On the $5$ remaining clinical tasks, its average rank is $5.0$ (from $4.4$ on $7$), against $3.2$ for BioSerenity-E1, $7.2$ for LaBraM, $8.2$ for EEGConformer and $8.4$ for EEGNet and BIOT.
On the $18$ remaining tasks, its average rank is $5.00$ (from $4.80$ on $20$), against $5.06$ for LaBraM, $6.06$ for REVE and $6.39$ for CTNet.
Its overall lead over LaBraM thus shrinks from $0.70$ to $0.06$.
Such overlaps are common among EEG foundation models, which are pretrained on most of the public EEG corpora.
A recent survey of EEG foundation models audits twelve benchmarks for pretraining exposure and lists record-level overlap checks among the open research directions~\citeapp{yuScalpEEGFoundation2026}.
NeuralBench flags the models pretrained on a downstream dataset, with hashed bars in its figures, but keeps their scores, as its authors ``did not notice a clear trend suggesting pretraining `leakage' improves downstream performance on the same data''~\citeapp{banvilleNeuralBenchUnifyingFramework2026}.
No analysis or number supports this observation.
BioSerenity-E1 is pretrained on the training sets of TUH Abnormal, TUH Events, TUH Seizure and TUH Artifacts, without their test sets~\citeapp{bettinardiBioSerenityE1SelfsupervisedEEG2025}.
Three of them are behind the pathology, clinical event and artifact tasks of NeuralBench.
The NeuralBench seizure task uses the CHB-MIT recordings instead.
Among the public models, BIOT is pretrained on TUH Abnormal and TUH Events, and BENDR, CBraMod and LUNA on the TUH EEG Corpus, of which both are subsets~\citeapp{banvilleNeuralBenchUnifyingFramework2026}.
REVE removes from its pretraining data the recordings used in its own downstream tasks, TUH Events and TUH Abnormal included, without describing how the recordings were matched or how many were removed~\citeapp{ouahidiREVEFoundationModel2025}.
Its pretraining data still include datasets that NeuralBench uses as downstream tasks, such as the Healthy Brain Network recordings.
Neither work reports the scores without the overlapping tasks, as we do above.

\begin{figure}[H]
    \centering
    \includegraphics{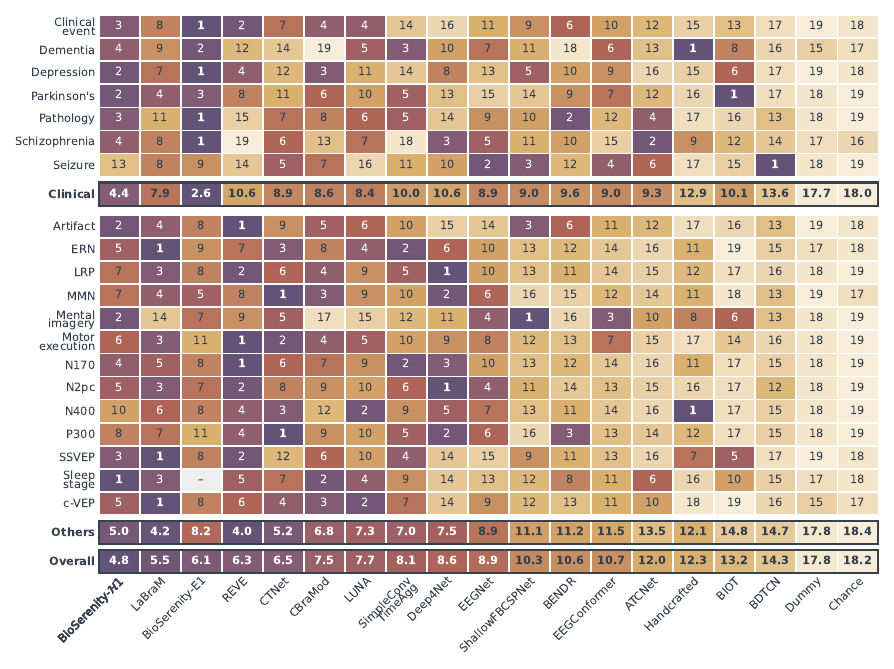}
    \caption{\textbf{NeuralBench ranks of all models.} As Fig.~\ref{fig:neuralbench}, for the $19$ models: BioSerenity-$\mathcal{H}$1, BioSerenity-E1, $6$ public EEG foundation models (LaBraM, REVE, LUNA, CBraMod, BIOT, BENDR), $8$ supervised architectures trained from scratch (CTNet, Deep4Net, SimpleConvTimeAgg, EEGConformer, EEGNet, ShallowFBCSPNet, ATCNet, BDTCN), a handcrafted-feature model, and two trivial baselines (Dummy, Chance).}
    \label{fig:neuralbench-all}
\end{figure}

\paragraph{Results}
Fig.~\ref{fig:neuralbench-all} shows the ranks of all $19$ models.
Table~\ref{tab:neuralbench-scores} shows the scores of BioSerenity-$\mathcal{H}$1, of BioSerenity-E1 and of the best public model on each task.

\begin{table}[H]
  \centering
  \caption{\textbf{NeuralBench scores.} Score of BioSerenity-$\mathcal{H}$1 ($109.2$M, $\mu_s = 0.1$), of BioSerenity-E1 and of the best public model on each task, mean $\pm$ SD over $3$ seeds, and the ranks of the two BioSerenity models among the $19$ models.
  BioSerenity-E1 has no sleep-staging run.
  The highest score of each task is in bold.
  BAcc: balanced accuracy.}
  \label{tab:neuralbench-scores}
  \begin{tabular}{ll|rr|rr|lr}
    \toprule
    Task & Metric & BioSerenity-$\mathcal{H}$1 & Rank & BioSerenity-E1 & Rank & Best public model & Score \\
    \midrule
    Clinical event & macro F1 & $0.532 \pm 0.026$ & $3$ & $\mathbf{0.564 \pm 0.007}$ & $1$ & REVE & $0.547 \pm 0.051$ \\
    Dementia & BAcc (\%) & $44.9 \pm 1.4$ & $4$ & $46.5 \pm 5.3$ & $2$ & Handcrafted & $\mathbf{47.5 \pm 0.0}$ \\
    Depression & BAcc (\%) & $90.3 \pm 0.7$ & $2$ & $\mathbf{91.2 \pm 1.0}$ & $1$ & CBraMod & $87.3 \pm 0.6$ \\
    Parkinson's & BAcc (\%) & $74.1 \pm 3.5$ & $2$ & $73.8 \pm 2.7$ & $3$ & BIOT & $\mathbf{77.2 \pm 1.7}$ \\
    Pathology & BAcc (\%) & $80.9 \pm 0.5$ & $3$ & $\mathbf{82.1 \pm 0.1}$ & $1$ & BENDR & $81.8 \pm 0.3$ \\
    Schizophrenia & BAcc (\%) & $68.3 \pm 4.9$ & $4$ & $\mathbf{73.5 \pm 4.5}$ & $1$ & ATCNet & $72.9 \pm 2.2$ \\
    Seizure & BAcc (\%) & $77.7 \pm 2.1$ & $13$ & $80.4 \pm 2.1$ & $9$ & BDTCN & $\mathbf{85.5 \pm 0.5}$ \\
    Artifact & macro F1 & $0.532 \pm 0.004$ & $2$ & $0.501 \pm 0.012$ & $8$ & REVE & $\mathbf{0.539 \pm 0.039}$ \\
    ERN & BAcc (\%) & $81.8 \pm 2.9$ & $5$ & $80.2 \pm 1.7$ & $9$ & LaBraM & $\mathbf{83.3 \pm 0.8}$ \\
    LRP & BAcc (\%) & $76.2 \pm 0.4$ & $7$ & $75.5 \pm 0.8$ & $8$ & Deep4Net & $\mathbf{79.5 \pm 0.3}$ \\
    MMN & BAcc (\%) & $57.8 \pm 1.1$ & $7$ & $58.6 \pm 0.2$ & $5$ & CTNet & $\mathbf{59.8 \pm 0.2}$ \\
    Mental imagery & BAcc (\%) & $30.3 \pm 2.1$ & $2$ & $26.9 \pm 1.8$ & $7$ & ShallowFBCSPNet & $\mathbf{33.1 \pm 1.1}$ \\
    Motor execution & BAcc (\%) & $48.2 \pm 1.8$ & $6$ & $41.5 \pm 0.9$ & $11$ & REVE & $\mathbf{58.8 \pm 2.3}$ \\
    N170 & BAcc (\%) & $73.2 \pm 0.2$ & $4$ & $69.7 \pm 1.5$ & $8$ & REVE & $\mathbf{75.5 \pm 1.3}$ \\
    N2pc & BAcc (\%) & $62.8 \pm 0.2$ & $5$ & $62.3 \pm 1.1$ & $7$ & Deep4Net & $\mathbf{65.3 \pm 0.7}$ \\
    N400 & BAcc (\%) & $61.9 \pm 1.7$ & $10$ & $62.2 \pm 1.4$ & $8$ & Handcrafted & $\mathbf{66.1 \pm 0.0}$ \\
    P300 & BAcc (\%) & $64.6 \pm 0.2$ & $8$ & $61.7 \pm 0.0$ & $11$ & CTNet & $\mathbf{67.4 \pm 0.4}$ \\
    SSVEP & BAcc (\%) & $83.7 \pm 1.2$ & $3$ & $30.0 \pm 0.9$ & $8$ & LaBraM & $\mathbf{96.5 \pm 0.2}$ \\
    Sleep stage & BAcc (\%) & $\mathbf{75.2 \pm 0.3}$ & $1$ & -- & -- & CBraMod & $72.9 \pm 0.5$ \\
    c-VEP & BAcc (\%) & $79.7 \pm 0.3$ & $5$ & $60.0 \pm 0.9$ & $8$ & LaBraM & $\mathbf{87.6 \pm 0.5}$ \\
    \bottomrule
\end{tabular}

\end{table}

\subsection{Embedding analysis details}\label{app:embedding-analysis}
\paragraph{Sampling}
Each record is cut into $30$-second segments of up to $23$ channels at $128$\,Hz, three segments per record.
Every $1$-second patch of every channel is embedded.
The records hold $25$ distinct channels of the 10-20 and 10-10 systems.
The untrained reference is the same architecture at its random initialization.
It embeds the same patches.
Patches with an RMS outside $0.1$--$100\,\mu$V are discarded, which removes flat and high-amplitude patches.
From the remaining patches, $50{,}000$ are drawn uniformly at random, skipping repeated embeddings, which would be at distance $0$ from each other.
The trained and the untrained backbones are read on the same $50{,}000$ patches.

\paragraph{Patch quantities}
The mean of each patch is removed before a Hann window is applied, so that the offset does not leak into the $\delta$ band.
The power spectrum is the squared modulus of the discrete Fourier transform of the windowed patch, at a $1$\,Hz resolution.
The power of a band sums the frequency bins from its lower edge, included, to its upper edge, excluded.
The relative band power is
\begin{equation}
    P_b = \frac{\sum_{\nu\in b} S(\nu)}{\sum_{b'}\sum_{\nu\in b'} S(\nu)},
\end{equation}
where $S(\nu)$ is the power at frequency $\nu$ and $b'$ runs over the five bands.
The RMS is that of the raw patch, in $\mu$V.

\paragraph{Neighbor readouts}
The $k = 10$ nearest neighbors of each embedding are exact Euclidean neighbors among the $50{,}000$ embeddings, the embedding itself excluded.
Neighbors may come from the same record as the patch.
For a categorical field $f$, the neighbor agreement is
\begin{equation}
    a_f = \frac{1}{nk}\sum_{i=1}^{n}\sum_{j\in\mathcal{N}_k(i)}\mathbf{1}[f_j = f_i],
\end{equation}
where $\mathbf{1}[\cdot]$ is $1$ when the neighbor $j$ has the value of the patch $i$ and $0$ otherwise.
Its chance level is the agreement of random neighbors,
\begin{equation}
    c_f = \sum_v \pi_v^2,
\end{equation}
where $\pi_v$ is the share of the $n$ patches with value $v$.
The neighbor correlation $\rho_f$ (Eq.~\eqref{eq:neighbor-correlation}) is $0$ by chance for every continuous field.

Table~\ref{tab:embedding-neighbours} gives the values of Fig.~\ref{fig:embedding-neighbours}.

\begin{table}[H]
    \centering
    \caption{\textbf{Neighbor readouts} of the $109.2$M backbones (Fig.~\ref{fig:embedding-neighbours}): neighbor correlation $\rho_f$ of the band powers and RMS (top) and neighbor agreement $a_f$ of the categorical fields (bottom), with its chance level $c_f$.
    The largest value of the trained backbones in each row is in bold.}
    \label{tab:embedding-neighbours}
    \begin{tabular}{lccccc}
    \toprule
    \textbf{Field} & untrained & basis & $\mu_s=0.1$ & $\mu_{rc}=0.1$ & chance \\
    \midrule
    $\delta$ (1-4 Hz) & $0.73$ & $\mathbf{0.82}$ & $0.66$ & $0.57$ & -- \\
    $\theta$ (4-8 Hz) & $0.44$ & $\mathbf{0.65}$ & $0.43$ & $0.49$ & -- \\
    $\alpha$ (8-13 Hz) & $0.56$ & $\mathbf{0.81}$ & $0.58$ & $0.58$ & -- \\
    $\beta$ (13-30 Hz) & $0.42$ & $\mathbf{0.85}$ & $0.62$ & $0.52$ & -- \\
    $\gamma$ (30-45 Hz) & $0.26$ & $\mathbf{0.89}$ & $0.69$ & $0.49$ & -- \\
    RMS & $0.21$ & $\mathbf{0.95}$ & $0.72$ & $0.61$ & -- \\
    \midrule
    Channel & $0.99$ & $0.92$ & $\mathbf{0.94}$ & $0.91$ & $0.05$ \\
    Region & $1.00$ & $0.93$ & $\mathbf{0.98}$ & $0.93$ & $0.18$ \\
    Source database & $0.17$ & $\mathbf{0.62}$ & $0.26$ & $0.32$ & $0.14$ \\
    \bottomrule
\end{tabular}

\end{table}

\paragraph{t-SNE maps}
The maps are computed with openTSNE~\citeapp{policarOpenTSNEModularPython2024} on the $50{,}000$ embeddings, in double precision, with a perplexity of $30$ and a PCA initialization.
After openTSNE's default early-exaggeration phase ($250$ iterations), the optimization runs $500$ iterations with an exaggeration of $1$, which shows clusters rather than continua.
The other settings are openTSNE's defaults.
A t-SNE map preserves neighborhoods, not distances or densities.
Table~\ref{tab:tsne-fidelity} reports how faithful the maps of Fig.~\ref{fig:embedding-tsne} are.
The trustworthiness~\citeapp{vennaNeighborhoodPreservationNonlinear2001} with $10$ neighbors and the Spearman correlation of the pairwise distances in the embedding space and in the map are computed on $5{,}000$ of the patches.
The kNN recall is the mean share of the $10$ nearest neighbors in the embedding space that are among the $10$ nearest neighbors in the map.
In Fig.~\ref{fig:embedding-tsne}, the patches are colored by the scalp region of their channel: frontopolar (Fp1, Fp2, Fpz), frontal (F3, F4, F7, F8, Fz), central (C3, C4, Cz, CP3, CP4), temporal (FT9, FT10, T7, T8), parietal (P3, P4, P7, P8, Pz) and occipital (O1, O2, Oz).

\begin{table}[H]
    \centering
    \caption{\textbf{Fidelity of the t-SNE maps} of the $109.2$M backbones (Fig.~\ref{fig:embedding-tsne}).
    Channel agreement: neighbor agreement of the channel among the $10$ nearest neighbors in the map.}
    \label{tab:tsne-fidelity}
    \begin{tabular}{@{}lcccc@{}}
        \toprule
        \textbf{Backbone} & \textbf{Trustworthiness} & \textbf{kNN recall} & \textbf{Distance correlation} & \textbf{Channel agreement} \\
        \midrule
        untrained & $0.995$ & $0.31$ & $0.60$ & $0.998$ \\
        basis & $0.987$ & $0.45$ & $0.38$ & $0.914$ \\
        $\mu_s = 0.1$ & $0.958$ & $0.51$ & $0.29$ & $0.963$ \\
        $\mu_{rc} = 0.1$ & $0.967$ & $0.23$ & $0.21$ & $0.986$ \\
        \bottomrule
    \end{tabular}
\end{table}

\subsection{Entropy regimes}\label{app:entropy-regimes}
\begin{figure}[H]
    \centering
\includegraphics[width=\textwidth]{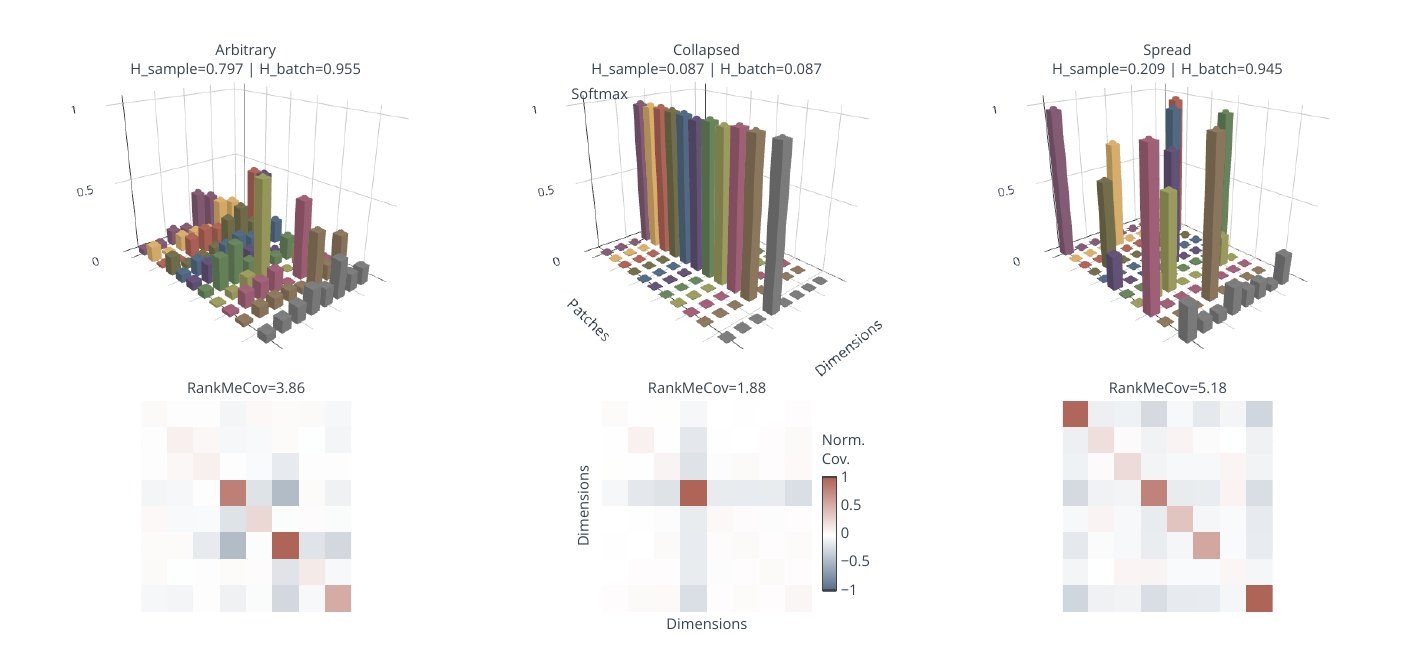}
    \caption{\textbf{Entropy regimes.} Toy batch of embeddings ($d = 8$).
Top: softmax-normalized embeddings per patch, with $\mathcal{H}_s$ and $\mathcal{H}_b$.
Bottom: normalized covariance of the embedding dimensions, with its effective rank (RankMeCov).
\emph{Arbitrary}: diffuse embeddings (high $\mathcal{H}_s$, high $\mathcal{H}_b$).
\emph{Collapsed}: all patches pick the same dimension (low $\mathcal{H}_s$, low $\mathcal{H}_b$).
\emph{Spread}: the regime targeted by $\mathcal{L}_{DC}$, with near one-hot embeddings on different dimensions (low $\mathcal{H}_s$, high $\mathcal{H}_b$) and the highest rank.}

    \label{fig:batch_embeddings}
\end{figure}

\subsection{Entropy minimization of discrete latent vectors}\label{app:entropy-proof}
In this appendix only, $\mathbf{X}$ and $\mathbf{Z}$ denote random vectors, and $\ln$ the natural logarithm.
The normalization by $\log d$ in Eq.~\eqref{eq:entropy} only rescales the entropies by a constant.

Let $\mathbf{X}$ be a random vector on the simplex $\mathcal{S}^{d-1}$, such as the softmax-normalized embedding $\tilde{\mbe}$ of a patch.
Let $\mathbf{Z}$ be a one-hot vector of $\R^d$ drawn from $\mathbf{X}$, with $\mathbb{P}(\mathbf{Z} = \mbu^{(k)} \mid \mathbf{X}) = X_k$, where $\mbu^{(k)}$ is the $k$-th vector of the canonical basis.
The sample and batch entropies of Eq.~\eqref{eq:se} estimate the conditional and marginal entropies of $\mathbf{Z}$:
\begin{equation}
    H(\mathbf{Z}|\mathbf{X}) = \mathbb{E}_{\mathbf{X}}\left[-\sum_{k=1}^{d} X_k \ln X_k\right] \quad\text{and}\quad H(\mathbf{Z}) = -\sum_{k=1}^{d} \bar{X}_k \ln \bar{X}_k,
\end{equation}
where $\bar{\mathbf{X}} = \mathbb{E}[\mathbf{X}]$ is the mean embedding, estimated by the batch mean.
Let $M$ be the uniform mixture of $d$ Dirac distributions on the canonical basis:
\begin{equation}
    M = \frac{1}{d}\sum_{k=1}^{d} \delta_{\mbu^{(k)}}.
\end{equation}
Both entropy terms can then be expressed as KL divergences to $M$:
\begin{align}
    H(\mathbf{Z}|\mathbf{X}) &= \ln d - \mathbb{E}_{\mathbf{X}}\left[D_{KL}\left(\mathbb{P}(\mathbf{Z}|\mathbf{X})\,\|\,M\right)\right], \label{eq:entropy-kl}\\
    H(\mathbf{Z}) &= \ln d - D_{KL}\left(\mathbb{P}(\mathbf{Z})\,\|\,M\right). \label{eq:batch-entropy-kl}
\end{align}

\emph{Proof.}
For any distribution $\mathbf{p}$ of $\mathbf{Z}$ on the canonical basis, $D_{KL}(\mathbf{p}\,\|\,M) = \sum_k p_k \ln(d\,p_k) = \ln d - H(\mathbf{p})$.
Taking $\mathbf{p} = \mathbb{P}(\mathbf{Z}|\mathbf{X})$ and averaging over $\mathbf{X}$ gives Eq.~\eqref{eq:entropy-kl}.
Taking $\mathbf{p} = \mathbb{P}(\mathbf{Z}) = \bar{\mathbf{X}}$ gives Eq.~\eqref{eq:batch-entropy-kl}. $\square$

The sample entropy also bounds the KL divergence from the nearest component of $M$ to each posterior:
\begin{equation}\label{eq:entropy-dirac}
    \mathbb{E}_{\mathbf{X}}\left[\min_{k} D_{KL}\left(\delta_{\mbu^{(k)}}\,\|\,\mathbb{P}(\mathbf{Z}|\mathbf{X})\right)\right] \le H(\mathbf{Z}|\mathbf{X}).
\end{equation}

\emph{Proof.}
$D_{KL}(\delta_{\mbu^{(k)}}\,\|\,\mathbb{P}(\mathbf{Z}|\mathbf{X})) = -\ln X_k$, whose minimum over $k$ is $-\ln \max_j X_j$.
Since $-\ln X_k \ge -\ln \max_j X_j$ for every $k$, $-\sum_k X_k \ln X_k \ge -\ln \max_j X_j$.
Taking the expectation over $\mathbf{X}$ gives Eq.~\eqref{eq:entropy-dirac}. $\square$

Maximizing the batch entropy thus minimizes the KL divergence from the aggregate posterior $\mathbb{P}(\mathbf{Z})$ to the Dirac-mixture prior $M$ (Eq.~\eqref{eq:batch-entropy-kl}).
Minimizing the sample entropy minimizes an upper bound on the KL divergence from the nearest component of $M$ to each posterior (Eq.~\eqref{eq:entropy-dirac}).
In the limit, $H(\mathbf{Z}|\mathbf{X}) \to 0$ implies $\max_k X_k \to 1$ in probability.
Each posterior $\mathbb{P}(\mathbf{Z}|\mathbf{X})$ then tends to a Dirac distribution $\delta_{\mbu^{(k(\mathbf{X}))}}$, whose component $k(\mathbf{X})$ depends on $\mathbf{X}$.

\bibliographystyleapp{IEEEtran}
\makeatletter\long\def\std@bibliography#1{%
\begin{thebibliography}{10}
\providecommand{\url}[1]{##1}
\csname url@samestyle\endcsname
\providecommand{\newblock}{\relax}
\providecommand{\bibinfo}[2]{##2}
\providecommand{\BIBentrySTDinterwordspacing}{\spaceskip=0pt\relax}
\providecommand{\BIBentryALTinterwordstretchfactor}{4}
\providecommand{\BIBentryALTinterwordspacing}{\spaceskip=\fontdimen2\font plus
\BIBentryALTinterwordstretchfactor\fontdimen3\font minus
  \fontdimen4\font\relax}
\providecommand{\BIBforeignlanguage}[2]{{%
\expandafter\ifx\csname l@##1\endcsname\relax
\typeout{** WARNING: IEEEtran.bst: No hyphenation pattern has been}%
\typeout{** loaded for the language `##1'. Using the pattern for}%
\typeout{** the default language instead.}%
\else
\language=\csname l@##1\endcsname
\fi
##2}}
\providecommand{\BIBdecl}{\relax}
\BIBdecl

\bibitem{ouahidiREVEFoundationModel2025}
Y.~E. Ouahidi, J.~Lys, P.~Th{\"o}lke, N.~Farrugia, B.~Pasdeloup, V.~Gripon,
  K.~Jerbi, and G.~Lioi, ``{{REVE}}: {{A Foundation Model}} for {{EEG}} --
  {{Adapting}} to {{Any Setup}} with {{Large-Scale Pretraining}} on 25,000
  {{Subjects}},'' Oct. 2025.

\bibitem{garridoRankMeAssessingDownstream2023}
Q.~Garrido, R.~Balestriero, L.~Najman, and Y.~Lecun, ``{{RankMe}}:
  {{Assessing}} the downstream performance of pretrained self-supervised
  representations by their rank,'' Jun. 2023.

\bibitem{obeidTempleUniversityHospital2016}
I.~Obeid and J.~Picone, ``The {{Temple University Hospital EEG Data Corpus}},''
  \emph{Frontiers in Neuroscience}, vol.~10, p. 196, 2016.

\bibitem{velosoBigDataResources2017}
L.~Veloso, J.~McHugh, E.~{von Weltin}, S.~Lopez, I.~Obeid, and J.~Picone, ``Big
  {{Data Resources}} for {{EEGs}}: {{Enabling Deep Learning Research}},'' in
  \emph{Proceedings of the {{IEEE Signal Processing}} in {{Medicine}} and
  {{Biology Symposium}} ({{SPMB}})}, 2017.

\bibitem{jingDevelopmentExpertLevelClassification2023}
J.~Jing and {others}, ``Development of {{Expert-Level Classification}} of
  {{Seizures}} and {{Rhythmic}} and {{Periodic Patterns}} during {{EEG
  Interpretation}},'' \emph{Neurology}, vol. 100, no.~17, pp. e1750--e1762,
  2023.

\bibitem{stevensonDatasetNeonatalEEG2019}
N.~J. Stevenson, K.~Tapani, L.~Lauronen, and S.~Vanhatalo, ``A {{Dataset}} of
  {{Neonatal EEG Recordings}} with {{Seizure Annotations}},'' \emph{Scientific
  Data}, vol.~6, p. 190039, 2019.

\bibitem{tangermannReviewBCICompetition2012}
M.~Tangermann, K.-R. M{\"u}ller, and {others}, ``Review of the {{BCI
  Competition IV}},'' \emph{Frontiers in Neuroscience}, vol.~6, p.~55, 2012.

\bibitem{miltiadousDatasetScalpEEG2023}
A.~Miltiadous and {others}, ``A {{Dataset}} of {{Scalp EEG Recordings}} of
  {{Alzheimer}}'s {{Disease}}, {{Frontotemporal Dementia}} and {{Healthy
  Subjects}} from {{Routine EEG}},'' \emph{Data}, vol.~8, no.~6, p.~95, 2023.

\bibitem{jamshidiLinearPredictiveCoding2025}
S.~Jamshidi, A.~I. Espinoza, Heinzman, May, E.~Y. Uc, N.~S. Narayanan, and
  S.~Dasgupta, ``Linear {{Predictive Coding Electroencephalography Algorithms
  Predict Mortality}} in {{Parkinson}}'s {{Disease}},'' \emph{Clinical
  Parkinsonism \& Related Disorders}, vol.~13, p. 100409, 2025.

\bibitem{alvarez-estevezInterdatabaseValidationDeep2021}
D.~{Alvarez-Estevez} and R.~M. Rijsman, ``Inter-{{Database Validation}} of a
  {{Deep Learning Approach}} for {{Automatic Sleep Scoring}},'' \emph{PLoS
  ONE}, vol.~16, no.~8, p. e0256111, 2021.

\bibitem{banvilleNeuralBenchUnifyingFramework2026}
H.~Banville, S.~{d'Ascoli}, S.~Dahan, J.~Rapin, M.~Careil, Y.~Benchetrit,
  J.~L{\'e}vy, S.~Panchavati \emph{et~al.}, ``{{NeuralBench}}: {{A Unifying
  Framework}} to {{Benchmark NeuroAI Models}},'' 2026.

\bibitem{yuScalpEEGFoundation2026}
K.~Yu, C.~Huang, Z.~Liu, J.~Chen, and K.~Wu, ``Scalp {{EEG Foundation Models}}:
  {{A Survey}} of {{Pretraining Paradigms}}, {{Context Design}}, and
  {{Evaluation Protocols}},'' Dec. 2026.

\bibitem{bettinardiBioSerenityE1SelfsupervisedEEG2025}
R.~G. Bettinardi, M.~Rahmouni, and U.~Gimenez, ``{{BioSerenity-E1}}: A
  self-supervised {{EEG}} model for medical applications,'' Mar. 2025.

\bibitem{policarOpenTSNEModularPython2024}
P.~G. Poli{\v c}ar, M.~Stra{\v z}ar, and B.~Zupan, ``{{openTSNE}}: {{A Modular
  Python Library}} for t-{{SNE Dimensionality Reduction}} and {{Embedding}},''
  \emph{Journal of Statistical Software}, vol. 109, no.~3, pp. 1--30, 2024.

\bibitem{vennaNeighborhoodPreservationNonlinear2001}
J.~Venna and S.~Kaski, ``Neighborhood {{Preservation}} in {{Nonlinear
  Projection Methods}}: {{An Experimental Study}},'' in \emph{Artificial
  {{Neural Networks}} -- {{ICANN}} 2001}, ser. Lecture {{Notes}} in {{Computer
  Science}}, vol. 2130.\hskip 1em plus 0.5em minus 0.4em\relax Springer, 2001,
  pp. 485--491.

\end{thebibliography}
}\makeatother
\bibliographyapp{IEEEtran_control,appendix}

\end{document}